\documentclass[journal,twocolumn]{IEEEtran}

\usepackage[T1]{fontenc}
\usepackage{amsmath,amssymb}
\usepackage{graphicx}
\usepackage{booktabs}
\usepackage{array}
\usepackage{multirow}
\usepackage{cite,url}

\begin{document}

\title{Evaluating Large-Scale EEG Foundation Models:
UBM, MIND-EEG, OmniEEG, and DenoLEM on the
EEG-FM-Compass Benchmark}

\author{Dingkun~Liu, Zhu~Chen, Zelong~Yu, Yuheng~Chen,
Qifeng~Li, Yaozhi~Wen, Bo~Chen, and Dongrui~Wu\textsuperscript{*},~%
\IEEEmembership{Fellow,~IEEE}%
\thanks{D.~Liu, Z.~Chen, Y.~Chen, B.~Chen and D.~Wu are with the
Ministry of Education Key Laboratory of Image Processing and
Intelligent Control, School of Artificial Intelligence and
Automation, Huazhong University of Science and Technology,
Wuhan 430074, China.}%
\thanks{D.~Liu, Z.~Chen, Z.~Yu, Q.~Li, Y.~Wen, and D.~Wu
are with Zhongguancun Academy, Beijing 100094, China.}%
\thanks{\textsuperscript{*}D.~Wu is the corresponding author
(e-mail: drwu09@gmail.com).}%
\thanks{EEG-FM-Compass code is available at
\protect\url{https://github.com/Dingkun0817/EEG-FM-Benchmark}.}}

\makeatletter
\IEEEaftertitletext{%
    \vspace*{-1.5\baselineskip}%
    \noindent\begin{minipage}{\textwidth}
        \centering
        \includegraphics[width=0.95\linewidth]{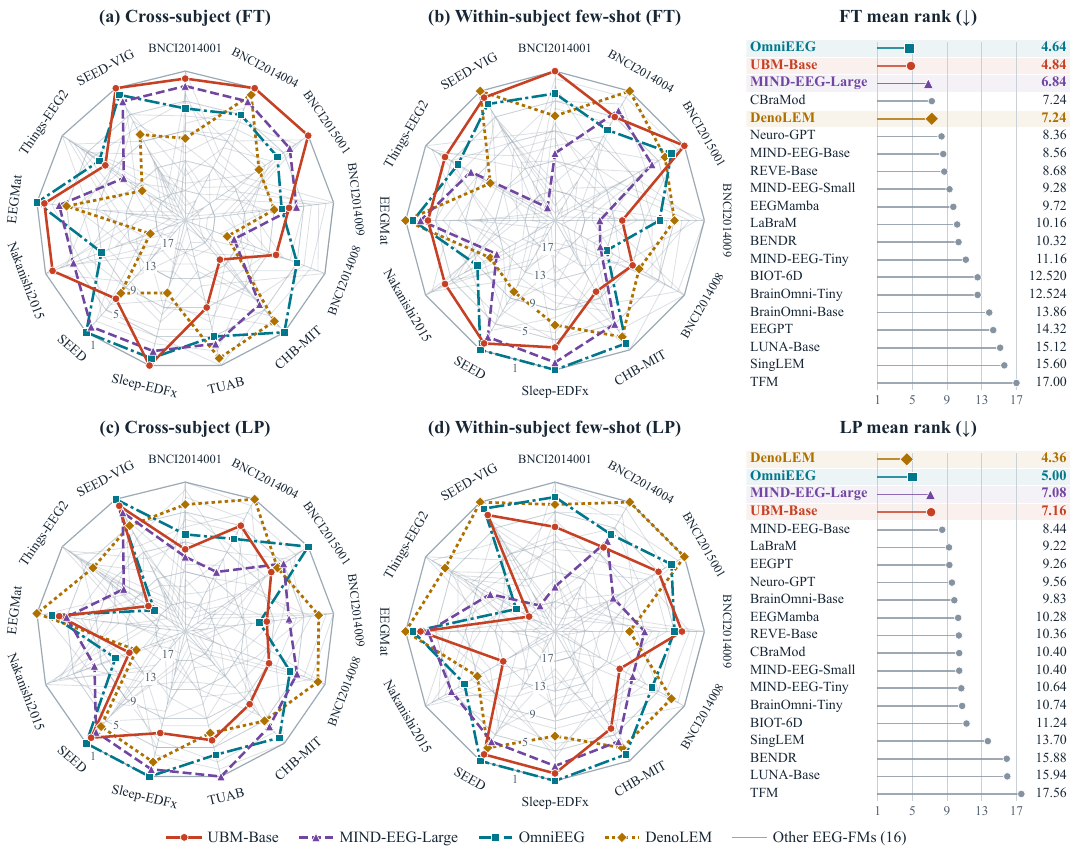}
        \def\@captype{figure}%
        \caption{Rankings of 20 EEG foundation models on EEG-FM-Compass under full fine-tuning (FT, top) and linear probing (LP, bottom). The radar charts show dataset-specific ranks for cross-subject (a, c) and within-subject few-shot (b, d) evaluation. The outermost ring denotes first place. The right column reports mean ranks across available settings for each strategy (lower is better).}
        \label{fig:ubm_overview}
    \end{minipage}\par
    \vspace{0.5\baselineskip}%
}
\makeatother

\maketitle

\begin{abstract}
Electroencephalography (EEG) foundation models aim to transfer
across acquisition systems and task paradigms with little or no
subject-specific calibration. To our knowledge, this is the first
systematic comparison of the Universal Brain Model (UBM),
MIND-EEG, OmniEEG, and DenoLEM under common EEG decoding
protocols.
Using EEG-FM-Compass, we evaluated 13 cross-subject and 12
within-subject few-shot settings across 13 datasets spanning
nine paradigms. We ranked models by their better score from
full fine-tuning and linear probing in each setting when both
were available. Among 20 EEG foundation models, UBM-Base, OmniEEG,
DenoLEM, and MIND-EEG-Large achieved the four best overall
mean ranks (4.64, 4.72, 6.48, and 6.80, respectively).
Among all 28 methods, including eight specialists,
OmniEEG ranked first (7.32), followed by UBM-Base (7.56),
DenoLEM (9.32), and MIND-EEG-Large (10.12).
In both comparisons, OmniEEG led cross-subject evaluation and
UBM-Base led few-shot evaluation. Specialists nevertheless
achieved the highest score in eight of the 12 few-shot settings. Among the 20 EEG foundation models, OmniEEG achieved the
best mean rank under full fine-tuning (4.64), whereas
DenoLEM ranked first under linear probing (4.36).
Mean rank improved with each increase in MIND-EEG model size,
but only nine of the 25 settings showed the same monotonic
improvement.
The EEG-FM-Compass code is available on~GitHub.
\end{abstract}


\par
\ifdim\dimexpr\pagegoal-\pagetotal\relax<5\baselineskip
  \newpage
\fi


\section{Introduction}
\label{sec:introduction}

\IEEEPARstart{A}{} brain--computer interface (BCI) translates
brain activity into commands for communication or control.
Electroencephalography (EEG) is widely used in BCIs because it
records brain activity noninvasively with millisecond temporal
resolution. A motor imagery BCI, for example, can control a
cursor by discriminating between EEG patterns associated with
imagined left- and right-hand
movements~\cite{tangermann2012BCICIV2A,leeb2007BCICIV2B,liu2026mirepnet}.
Clinical applications of EEG decoding include seizure detection
in continuous recordings and sleep staging in overnight
studies~\cite{Shoeb2009chbmit,kemp2000sleepedfx}.

The EEG features relevant to these applications differ in their
spatial and temporal scales. Motor imagery classification relies
in part on the spatial distribution of sensorimotor rhythms,
whereas sleep staging involves characterizing changes in brain
rhythms over longer intervals. Variations in electrode layouts
and sampling rates further complicate transfer across acquisition
systems. Even with a fixed montage, EEG patterns associated with
the same class can vary across
subjects~\cite{faller2012_15001,compass}.

\begin{figure*}[!t]
    \centering
    \includegraphics[width=0.74\linewidth]{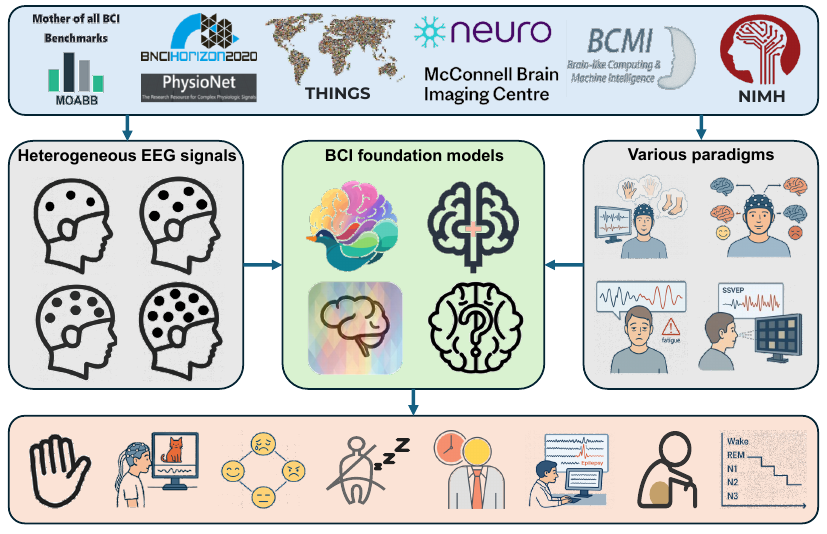}
    \caption{Pretraining of EEG foundation models on heterogeneous
    recordings and adaptation to downstream tasks. Reproduced
    from EEG-FM-Compass~\cite{compass}.}
    \label{fig:FM_scheme}
\end{figure*}

Training a separate decoder for each application can require
subject-specific calibration in BCIs or extensive expert
annotation in clinical studies. As illustrated in
Fig.~\ref{fig:FM_scheme}, EEG foundation models (EEG-FMs) are
typically pretrained on large collections of heterogeneous
recordings using self-supervised
objectives~\cite{bendr,labram,cbramod}. Transferring the resulting
representations to downstream tasks can reduce the need for
task-specific supervision.

Large-scale pretraining introduces a further challenge because
recordings can differ in both sensor configuration and modality.
The Universal Brain Model (UBM) combines modality-specific input
projections with a shared Transformer encoder~\cite{ubm}.
The publicly released UBM-Base checkpoint was pretrained on
approximately 61,000 hours of brain recordings from five
modalities~\cite{modelcard}. Within EEG, MIND-EEG encodes
electrode locations and patch onset times to accommodate
differences in montages and sampling rates. Its four variants
range from 18 to 108 million parameters and were pretrained on
approximately 800,000 hours of EEG from 353
datasets~\cite{chen2026mind}. OmniEEG uses a brain atlas to
represent electrodes from different montages in a common source
space~\cite{omnieegsite}. Throughout this paper, OmniEEG denotes
the publicly released OmniEEG-0.1-Large model with 282 million
parameters. DenoLEM assigns electrodes to 20 scalp regions
based on their three-dimensional coordinates and was pretrained
to reconstruct denoised EEG from raw recordings~\cite{yu2026denolem}.

The transfer performance of a pretrained encoder depends on
both the source of supervision and the adaptation strategy.
In cross-subject evaluation, only other subjects contribute
labeled data for adaptation. In within-subject few-shot
evaluation, adaptation is restricted to a small labeled subset
of the target subject's recordings. Under either protocol,
linear probing fits a linear readout to frozen features, whereas
full fine-tuning jointly optimizes the encoder and the readout
using the same labeled data.

In our earlier work, we introduced EEG-FM-Compass to compare
12 EEG-FMs with eight specialist methods under both
protocols~\cite{compass}. Although full fine-tuning generally
outperformed linear probing, EEGNet, a compact convolutional
network trained from scratch, ranked first in more settings
than any other method~\cite{compass,eegnet}. We therefore
examined whether fine-tuning large-scale EEG-FMs yielded an
advantage over specialist decoders under each protocol. We also
assessed whether the average gains reported for larger MIND-EEG
variants~\cite{chen2026mind} extended to individual tasks.

We evaluated UBM-Base, all four MIND-EEG variants, OmniEEG,
and DenoLEM on the 13 datasets spanning nine paradigms in
EEG-FM-Compass.
We included REVE-Base~\cite{el2025reve} as an additional baseline
and retained the published results for the original 20
methods~\cite{compass}. We ranked methods within each setting using the better score when both strategies were available. We then averaged each
method's ranks over all settings with available results.

Figure~\ref{fig:ubm_overview} presents the rankings of
the 20 EEG-FMs separately for full fine-tuning and linear
probing. Under full fine-tuning, OmniEEG ranked first
(mean rank 4.64), followed by UBM-Base (4.84) and
MIND-EEG-Large (6.84). DenoLEM and CBraMod tied for
fourth (7.24). Under linear probing, DenoLEM ranked first
(4.36), followed by OmniEEG (5.00), MIND-EEG-Large (7.08),
and UBM-Base (7.16).

Full fine-tuning outperformed linear probing in 19 of the 25
settings for UBM-Base, 18 for MIND-EEG-Large, 21 for OmniEEG,
and 17 for DenoLEM. All four models benefited from full
fine-tuning in five of the six motor imagery settings. Among all 28 methods,
UBM-Base achieved the highest cross-subject balanced accuracy
on two of these datasets, whereas specialist methods achieved
the highest few-shot balanced accuracy on all three. Across the
benchmark, specialists ranked first in five of the 13
cross-subject settings and eight of the 12 few-shot settings.

\section{Related Work}
\label{sec:related}

\subsection{EEG and Multimodal Brain Foundation Models}

Self-supervised pretraining of EEG-FMs has primarily focused
on learning spatiotemporal representations from heterogeneous
recordings~\cite{liu2025sdda}. BENDR employs contrastive learning to discriminate
masked latent representations from distractors~\cite{bendr}.
LaBraM and UBM predict discrete tokens obtained through neural
spectrum prediction~\cite{labram} and waveform
quantization~\cite{ubm}, respectively. MIND-EEG directly
reconstructs masked waveforms~\cite{chen2026mind}, whereas
OmniEEG incorporates frequency-domain supervision with equal
weighting across five frequency bands~\cite{omnieegsite}. DenoLEM adopts a denoising objective that reconstructs
artifact-reduced EEG from raw recordings~\cite{yu2026denolem}.

Spatial modeling is particularly important for generalization
across heterogeneous electrode configurations. CBraMod employs
separate attention mechanisms to capture spatial and temporal
dependencies~\cite{cbramod}. REVE incorporates three-dimensional
electrode coordinates and temporal information into its positional
encoding~\cite{el2025reve}. MIND-EEG further accommodates bipolar
recordings by encoding both electrode locations~\cite{chen2026mind}.
OmniEEG introduces anatomical priors through a shared source-space
representation of electrode sensitivities~\cite{omnieegsite}.

Recent studies have extended foundation models to multiple
brain recording modalities. BrainOmni integrates EEG and
magnetoencephalography (MEG) through a tokenizer conditioned
on sensor geometry and type~\cite{xiao2025brainomni}.
UBM extends multimodal pretraining to five recording modalities
through modality-specific input projections and a shared
Transformer encoder. Its pretraining objectives combine masked
signal modeling with stimulus feature prediction when paired
stimuli are available~\cite{ubm}.

\subsection{Benchmarks for EEG Transfer}

Several benchmarks have investigated the relationship between
model scale and downstream performance. OmniEEG-Bench reported
an association between larger model sizes and better average
ranks~\cite{lu2026omnieegbench}, whereas EEG-Arena observed no
consistent positive relationship between parameter count and
transfer performance across model families~\cite{chen2026arena}.
EEG-FM-Bench further investigated the alignment between
pretraining and downstream objectives through gradient and
representation analyses~\cite{xiong}. These findings underscore
the difficulty of isolating the effect of model size across
heterogeneous architectures and pretraining strategies.

The original evaluations of UBM, MIND-EEG, OmniEEG, and
DenoLEM adopted different evaluation protocols. NeuralBench
aggregated normalized performance across 74 tasks into
modality-specific scores for UBM~\cite{ubm}. MIND-EEG was
evaluated following EEG-Arena protocols, with balanced
accuracy reported separately for full fine-tuning and
linear probing~\cite{chen2026mind}. OmniEEG was evaluated
with a frozen encoder using linear readout or attentive
pooling~\cite{omnieegsite}. DenoLEM was evaluated using
full fine-tuning on EEG-Arena and linear probing on
OmniEEG-Bench~\cite{yu2026denolem}.

EEG-FM-Compass provides a unified framework for evaluating
EEG-FMs and specialist models under cross-subject and
within-subject few-shot protocols~\cite{compass}. It preserves
task-specific evaluation metrics and aggregates performance
through mean ranks across datasets and protocols. This framework
enables systematic comparisons of transferability, adaptation
strategies, and model scaling across diverse EEG paradigms.

\section{Large-Scale EEG Foundation Models}
\label{sec:models}

\subsection{Universal Brain Model}
\label{sec:ubm}

UBM uses modality-specific tokenizers and a Transformer encoder
shared across five recording modalities~\cite{ubm}. For EEG,
a convolutional tokenizer embeds nonoverlapping 0.5-s patches
from each channel. Each token also encodes the patch's temporal
position, the electrode's three-dimensional coordinates, and
the recording modality. UBM-Base uses a 12-layer encoder with
a hidden dimension of 768~\cite{modelcard}.

UBM masks 75\% of the patches in each window at random during
pretraining and passes only the visible patches to the
encoder~\cite{ubm}.
For each masked EEG patch, the decoder predicts discrete codes
obtained by applying four-stage residual vector quantization
to the standardized waveform. To preserve amplitude information
lost during standardization, the decoder also predicts the
logarithm of the patch's standard deviation.

\subsection{MIND-EEG}
\label{sec:mind_eeg}

MIND-EEG incorporates channel geometry and physical time into
a Transformer-based masked autoencoder~\cite{chen2026mind}.
For a bipolar channel, the spatial descriptor includes the
midpoint of the electrode pair and the displacement vector
between the electrodes. Its direction encodes the electrode
order, and its magnitude gives the interelectrode distance.
Rotary positional embeddings encode time in seconds, allowing
attention to reflect the elapsed time between patches across
sampling rates.

During pretraining, the decoder reconstructs the missing
waveforms using the same spatial and temporal information as
the encoder. The reconstruction loss is the mean absolute
error over samples in the masked patches.
The four variants (Tiny, Small, Base, and Large) differ in
encoder depth, embedding dimension, and number of attention heads.

\subsection{OmniEEG}
\label{sec:omnieeg}

OmniEEG represents electrodes from different montages in a
common anatomical reference frame~\cite{omnieegsite}. A fixed EEG
forward model estimates each electrode's relative sensitivity
to activity in 166 brain regions. A spatial encoder combines
this sensitivity profile with the electrode's three-dimensional
coordinates. OmniEEG-0.1-Large adds spatial and temporal
embeddings to each 0.5-s patch embedding and processes the
resulting tokens with a 22-layer Transformer.

During pretraining, OmniEEG predicts the spectral power of
the original EEG from the visible patches~\cite{omnieegsite}.
To limit the influence of high-power, low-frequency components,
OmniEEG standardizes log power separately within the delta,
theta, alpha, beta, and gamma bands. The frequency-domain loss
is the arithmetic mean of the five band-specific losses.

\subsection{DenoLEM}
\label{sec:denolem}

DenoLEM maps EEG recordings with heterogeneous electrode
montages to a common spatiotemporal representation~\cite{yu2026denolem}.
For each 2-s window, a convolutional tokenizer embeds
nonoverlapping 0.5-s patches from each channel and incorporates
the corresponding electrode coordinates. A learned query
for each of 20 scalp regions aggregates the electrode
embeddings within that region at each time step. This yields
a fixed grid of 80 token positions, with unobserved regions
masked during attention.

The 14-layer Transformer encoder has a hidden dimension of 768.
In each layer, four attention heads model spatial dependencies
across regions, four model temporal dependencies within each
region, and four capture global dependencies across all valid
tokens. DenoLEM was pretrained on approximately 15,000 hours
of publicly available scalp EEG using raw recordings as inputs
and their artifact-reduced counterparts as reconstruction
targets~\cite{yu2026denolem}.

\section{Experiments}
\label{sec:protocol}

\subsection{Datasets}
\label{sec:datasets}

We evaluated UBM-Base, all four MIND-EEG variants, OmniEEG,
and DenoLEM on the 13 EEG datasets included in
EEG-FM-Compass~\cite{compass}.
These datasets span nine paradigms, including motor imagery (MI),
P300 detection, clinical assessment, sleep staging, emotion
recognition, steady-state visual evoked potential (SSVEP)
recognition, mental workload assessment, visual decoding,
and vigilance estimation.

Eleven datasets involved classification. On Things-EEG2,
we matched EEG responses to images. On SEED-VIG, we
estimated the percentage of eye closure (PERCLOS)
by regression.
Table~\ref{tab:datasets} summarizes the dataset characteristics
and within-subject calibration protocols.

\begin{table*}[!t]
\centering
\caption{EEG inputs and within-subject calibration sets. Hz gives the source sampling rate and s the input duration.
Cross and Few count test folds per seed. Support counts are per subject or case.}
\label{tab:datasets}
\footnotesize
\setlength{\tabcolsep}{2pt}
\renewcommand{\arraystretch}{1.16}
\begin{tabular*}{\textwidth}{@{\extracolsep{\fill}}llrrrrrrrl@{}}
\toprule
& & \multicolumn{3}{c}{EEG input} & & \multicolumn{2}{c}{Folds}
& \multicolumn{2}{c}{Within-subject calibration} \\
\cmidrule(lr){3-5}\cmidrule(lr){7-8}\cmidrule(l){9-10}
Dataset & Task & Ch. & Hz & s & Examples
& Cross & Few & Support & Selection rule \\
\midrule
BNCI2014001~\cite{tangermann2012BCICIV2A} & Motor imagery & 22 & 250 & 4 & 2,592 & 9 & 9 & 84 & 30\% per class \\
BNCI2014004~\cite{leeb2007BCICIV2B} & Motor imagery & 3 & 250 & 4 & 1,400 & 9 & 9 & 36--48 & 30\% per class \\
BNCI2015001~\cite{faller2012_15001} & Motor imagery & 13 & 512 & 4 & 2,400 & 12 & 12 & 60 & 30\% per class \\
\addlinespace[2pt]
BNCI2014009~\cite{arico2014} & P300 detection & 16 & 256 & 1 & 5,760 & 10 & 10 & 57 & 10\% per class \\
BNCI2014008~\cite{riccio2013_14009} & P300 detection & 8 & 256 & 1 & 33,600 & 8 & 8 & 210 & 5\% per class \\
\addlinespace[2pt]
CHB-MIT~\cite{Shoeb2009chbmit} & Seizure detection & 18 & 256 & 4 & 29,840 & 23 & 23 & 152--192 & First retained segment per class \\
TUAB~\cite{lopez2015tuab} & Abnormality detection & 21 & 250 & 10 & 53,604 & 10 & --- & --- & --- \\
\addlinespace[2pt]
Sleep-EDFx~\cite{kemp2000sleepedfx} & Sleep staging & 2 & 100 & 30 & 414,961 & 10 & 78 & 223--574 & 10\% per class \\
SEED~\cite{zheng2015seed} & Emotion recognition & 62 & 200 & 1 & 50,910 & 15 & 15 & 674 & One film clip per class \\
Nakanishi2015~\cite{nakanishi2015nakanishi} & SSVEP recognition & 8 & 256 & 4 & 1,620 & 9 & 9 & 144 & 80\% per class \\
EEGMat~\cite{zyma2019eegmat} & Mental workload & 19 & 500 & 4 & 1,080 & 36 & 36 & 18 & 60\% per class \\
Things-EEG2~\cite{gifford2022things2} & EEG--image matching & 63 & 1,000 & 1 & 51,620 & 10 & 10 & 4,962 & Three images per training class \\
SEED-VIG~\cite{zheng2017multimodal} & Vigilance estimation & 17 & 200 & 8 & 18,585 & 21 & 21 & 88 & 10\% of windows \\
\bottomrule
\end{tabular*}
\end{table*}

For BNCI2014004 and BNCI2015001, we retained the first
4~s of each trial. For BNCI2014009, we extracted 1-s EEG
epochs spanning 0.2~s before and 0.8~s after stimulus onset.
For Things-EEG2, we averaged repeated EEG responses to each
image, yielding 4,962 training examples and 200 test examples
per subject. The 200 test images constituted the candidate
pool for two-way matching.

\subsection{Evaluation Protocols}
\label{sec:eval_protocols}

\begin{figure*}[!t]
\centering
\includegraphics[width=0.985\textwidth]{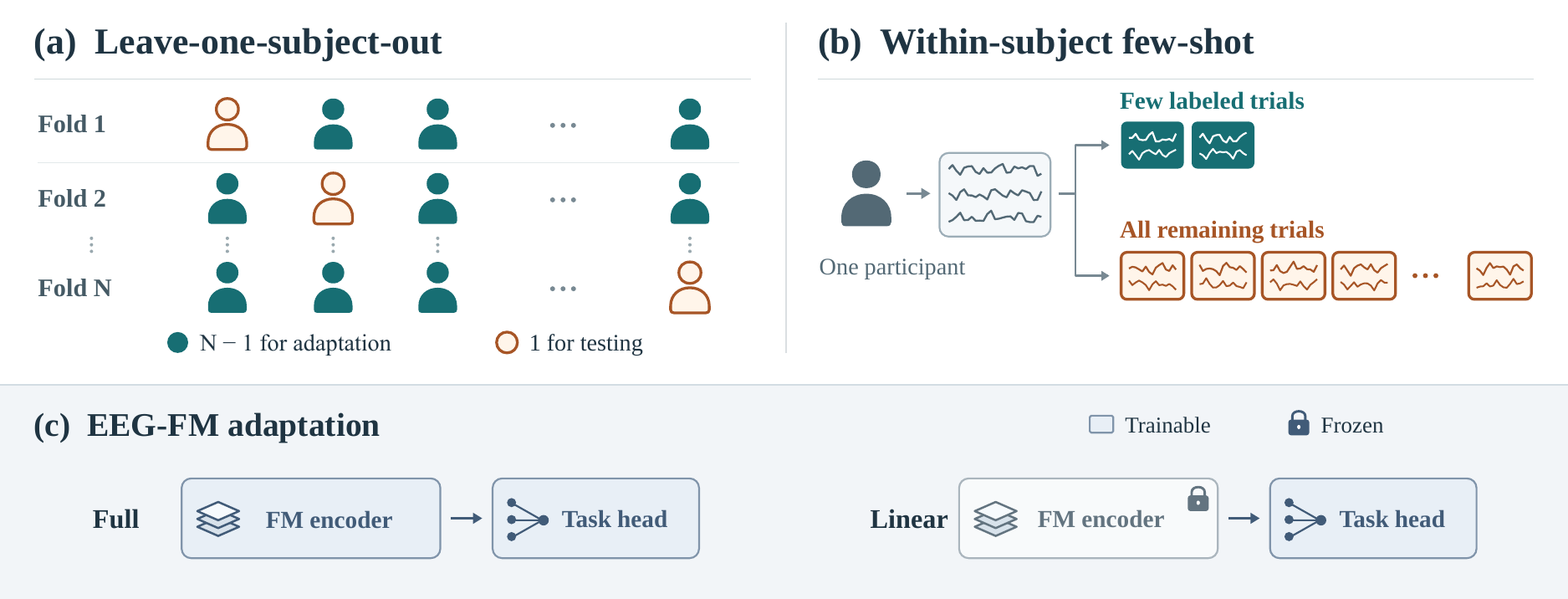}
\caption{Evaluation protocols and adaptation strategies.
(a) Leave-one-subject-out evaluation.
(b) Within-subject few-shot adaptation.
(c) Full fine-tuning updates both the encoder and the task
head, whereas linear probing updates only the head.
Trial counts and ordering are schematic.}
\label{fig:splits}
\end{figure*}

We followed the two evaluation protocols defined in
EEG-FM-Compass~\cite{compass}, which differ in the source of
labeled data for adaptation (Fig.~\ref{fig:splits}).
Each combination of a dataset and a protocol constituted
an evaluation setting. The 25 settings comprised 13
cross-subject and 12 within-subject few-shot evaluations.
We excluded TUAB from the few-shot evaluation because
each subject had only one diagnostic label.

\subsubsection{Cross-Subject Generalization}

We adopted leave-one-subject-out (LOSO) cross-validation
on ten datasets (Fig.~\ref{fig:splits}(a)). Each subject
served as the test subject once, with labeled data from
all remaining subjects used for adaptation. For CHB-MIT,
we partitioned the data by case identifier. On CHB-MIT
and SEED, we included all retained examples in each
partition and applied the predefined calibration splits
only in within-subject evaluation.

We performed subject-wise tenfold cross-validation on
Sleep-EDFx, TUAB, and Things-EEG2. On Things-EEG2,
each fold used EEG responses to the training images from
nine subjects for adaptation and responses to the test
images from the remaining subject for evaluation.

\subsubsection{Within-Subject Few-Shot Adaptation}

We adapted a separate decoder for each subject or case
using a labeled support set and evaluated it on distinct
trials from the same subject or case (Fig.~\ref{fig:splits}(b)).
The support set size followed the dataset-specific protocols
of EEG-FM-Compass~\cite{compass} (Table~\ref{tab:datasets}).

For classification datasets with a prescribed calibration
fraction, we selected the corresponding proportion of
trials from each class in their stored order. For CHB-MIT,
SEED, and Things-EEG2, we followed the predefined event
or stimulus partitions. For SEED-VIG, we randomly sampled
88 windows per subject without replacement for each seed.

\subsubsection{Adaptation Strategies}

We compared full fine-tuning (\emph{Full}) and linear probing
(\emph{Linear}) for UBM-Base, all four MIND-EEG variants,
OmniEEG, DenoLEM, and REVE-Base.

As illustrated in Fig.~\ref{fig:splits}(c), \emph{Full}
jointly updated the encoder and a newly initialized linear
task head. In \emph{Linear}, we froze the encoder, extracted
features in evaluation mode, and trained only the linear head.
We used cross-entropy for classification, a symmetric
contrastive loss for EEG--image matching, and mean squared
error for regression.

\subsection{Compared Approaches}
\label{sec:compared_approaches}

We compared 20 EEG-FMs and eight specialist approaches,
counting each model variant separately. We retained the
published results for 12 EEG-FMs and all eight specialists
from Tables~2 and~3 of EEG-FM-Compass~\cite{compass}.
The specialists comprised seven neural decoders trained
from scratch and a conventional machine learning baseline
tailored to each task. We evaluated UBM-Base, the four
MIND-EEG variants, OmniEEG, and DenoLEM described in
Section~\ref{sec:models}, with REVE-Base~\cite{el2025reve}
as an additional EEG-FM baseline.

For the 8 newly evaluated models, we resampled EEG
signals to 200~Hz. Within each trial, we normalized each
channel using the median and interquartile range for
UBM-Base and the mean and standard deviation for MIND-EEG,
OmniEEG, and REVE-Base. Bandpass filtering was applied
to all models except OmniEEG and DenoLEM.

For DenoLEM, we further resampled EEG signals to 160~Hz.
Within each 2-s window, we subtracted the temporal mean
of each channel and normalized the centered signals by
their root mean square across all valid channels and
time points~\cite{yu2026denolem}. For bipolar derivations
on CHB-MIT and Sleep-EDFx, we used the midpoint of each
electrode pair as the channel location.

\begin{table*}[p]
\centering
\caption{Balanced accuracy (\%, $\uparrow$). Bold and underlined scores rank first and second within each setting, respectively.
Full and Linear count separately.
$\ddagger$ indicates potential pretraining overlap. Dashes denote unavailable scores.}
\label{tab:bench_1}
\fontsize{6.8}{6.8}\selectfont
\setlength{\tabcolsep}{1.65pt}
\renewcommand{\arraystretch}{0.93}
\setlength{\aboverulesep}{1.0pt}
\setlength{\belowrulesep}{1.25pt}
\newcommand{\pretrainmark}{\raisebox{0.53ex}[0pt][0pt]{$\scriptstyle\ddagger$}}
\begin{tabular*}{\textwidth}{@{\extracolsep{\fill}}ccl*{7}{c}@{}}
\toprule
Protocol & Group & Method & BNCI2014001 & BNCI2014004 & BNCI2015001 & BNCI2014009 & BNCI2014008 & CHB-MIT & TUAB \\
\midrule
\multirow{48}{*}{\rotatebox{90}{\textit{Cross-subject}}} & \multirow{8}{*}{Specialist} & Traditional ML & 38.19 & 73.24 & 56.42 & 65.14 & 58.69 & 69.09$_{\pm0.04}$ & 66.03$_{\pm0.25}$ \\
 &  & EEGNet & 44.97$_{\pm0.57}$ & 76.38$_{\pm0.59}$ & 63.40$_{\pm1.32}$ & \underline{78.39}$_{\pm0.44}$ & \textbf{72.29}$_{\pm0.17}$ & 77.36$_{\pm0.54}$ & 77.03$_{\pm0.67}$ \\
 &  & ShallowConv & 44.80$_{\pm0.50}$ & 74.23$_{\pm0.39}$ & 63.89$_{\pm0.80}$ & 78.05$_{\pm0.62}$ & 69.92$_{\pm0.05}$ & \textbf{80.18}$_{\pm0.22}$ & 79.81$_{\pm0.12}$ \\
 &  & LMDA & 46.80$_{\pm0.31}$ & 74.88$_{\pm0.67}$ & 61.40$_{\pm0.94}$ & \textbf{78.45}$_{\pm0.46}$ & \underline{71.74}$_{\pm0.12}$ & 77.47$_{\pm0.41}$ & 62.69$_{\pm1.52}$ \\
 &  & CNN-T & 39.15$_{\pm0.56}$ & 71.20$_{\pm0.42}$ & 59.64$_{\pm1.41}$ & 61.50$_{\pm1.71}$ & 51.93$_{\pm0.16}$ & 76.34$_{\pm0.61}$ & 73.20$_{\pm0.73}$ \\
 &  & Deformer & 41.53$_{\pm0.67}$ & 74.86$_{\pm0.82}$ & 63.06$_{\pm1.17}$ & 76.89$_{\pm0.14}$ & 57.75$_{\pm1.21}$ & \underline{79.77}$_{\pm0.14}$ & 81.48$_{\pm0.21}$ \\
 &  & Conformer & 41.64$_{\pm1.23}$ & 74.17$_{\pm0.49}$ & 59.10$_{\pm2.14}$ & 76.78$_{\pm0.33}$ & 67.87$_{\pm0.11}$ & 78.58$_{\pm0.56}$ & 77.78$_{\pm0.04}$ \\
 &  & TSception & 41.58$_{\pm0.63}$ & 69.51$_{\pm0.99}$ & 57.65$_{\pm1.51}$ & 51.77$_{\pm0.70}$ & 50.40$_{\pm0.09}$ & 74.37$_{\pm0.53}$ & 79.26$_{\pm0.49}$ \\
\cmidrule{2-10}
 & \multirow{20}{*}{Full} & BENDR & 51.11$_{\pm0.25}$ & 73.35$_{\pm0.06}$ & 62.68$_{\pm0.49}$ & 73.46$_{\pm0.28}$ & 65.01$_{\pm0.18}$ & 75.50$_{\pm0.93}$ & \pretrainmark{}79.09$_{\pm0.16}$ \\
 &  & BIOT-6D & 34.27$_{\pm0.93}$ & 70.22$_{\pm1.32}$ & 63.94$_{\pm1.20}$ & 58.14$_{\pm0.33}$ & 54.77$_{\pm0.21}$ & \pretrainmark{}74.85$_{\pm0.33}$ & \pretrainmark{}77.90$_{\pm0.14}$ \\
 &  & LaBraM & 46.93$_{\pm1.43}$ & 76.97$_{\pm1.08}$ & 64.14$_{\pm1.03}$ & 70.31$_{\pm0.24}$ & 63.07$_{\pm0.97}$ & 70.87$_{\pm0.59}$ & 76.23$_{\pm0.27}$ \\
 &  & Neuro-GPT & 46.97$_{\pm0.71}$ & 77.70$_{\pm0.70}$ & 60.62$_{\pm1.63}$ & 75.97$_{\pm0.53}$ & 68.59$_{\pm0.25}$ & 73.27$_{\pm0.27}$ & \pretrainmark{}79.50$_{\pm0.17}$ \\
 &  & EEGPT & 32.24$_{\pm1.45}$ & 71.37$_{\pm0.16}$ & 59.88$_{\pm1.39}$ & 62.77$_{\pm1.85}$ & 58.24$_{\pm0.40}$ & 66.91$_{\pm2.89}$ & 77.67$_{\pm0.17}$ \\
 &  & CBraMod & \textbf{53.03}$_{\pm0.22}$ & 75.45$_{\pm0.35}$ & 63.47$_{\pm0.36}$ & 77.30$_{\pm0.28}$ & 69.91$_{\pm0.06}$ & 74.23$_{\pm0.19}$ & \pretrainmark{}79.98$_{\pm0.11}$ \\
 &  & TFM & 32.02$_{\pm0.66}$ & 60.12$_{\pm3.00}$ & 55.35$_{\pm1.46}$ & 53.10$_{\pm0.48}$ & 52.99$_{\pm0.29}$ & \pretrainmark{}63.46$_{\pm0.60}$ & \pretrainmark{}75.65$_{\pm0.07}$ \\
 &  & BrainOmni-Tiny & 41.58$_{\pm0.80}$ & 70.13$_{\pm0.89}$ & 61.88$_{\pm0.30}$ & 70.48$_{\pm0.23}$ & 61.40$_{\pm0.17}$ & --- & 72.92$_{\pm0.25}$ \\
 &  & BrainOmni-Base & 40.93$_{\pm0.83}$ & 69.30$_{\pm0.89}$ & 60.64$_{\pm0.39}$ & 70.87$_{\pm0.29}$ & 59.31$_{\pm0.06}$ & --- & 80.49$_{\pm0.29}$ \\
 &  & EEGMamba & 45.72$_{\pm0.54}$ & 73.30$_{\pm0.57}$ & 61.53$_{\pm0.50}$ & 76.01$_{\pm0.05}$ & 68.18$_{\pm0.05}$ & 75.92$_{\pm0.21}$ & \pretrainmark{}80.90$_{\pm0.10}$ \\
 &  & SingLEM & 30.57$_{\pm0.10}$ & 67.31$_{\pm0.18}$ & 54.47$_{\pm0.62}$ & 71.98$_{\pm0.56}$ & 63.42$_{\pm0.13}$ & 60.78$_{\pm1.82}$ & 50.80$_{\pm1.02}$ \\
 &  & LUNA-Base & 28.86$_{\pm0.50}$ & 56.17$_{\pm3.14}$ & 55.71$_{\pm1.37}$ & 51.67$_{\pm0.54}$ & 50.00$_{\pm0.04}$ & 78.12$_{\pm0.61}$ & \pretrainmark{}81.92$_{\pm0.07}$ \\
 &  & REVE-Base & 50.48$_{\pm0.47}$ & \pretrainmark{}76.73$_{\pm0.62}$ & \pretrainmark{}\underline{67.72}$_{\pm0.58}$ & \pretrainmark{}70.02$_{\pm0.32}$ & \pretrainmark{}61.66$_{\pm0.19}$ & 73.68$_{\pm0.62}$ & 82.03$_{\pm0.19}$ \\
 &  & MIND-EEG-Tiny & 39.61$_{\pm0.12}$ & 75.99$_{\pm0.23}$ & 64.68$_{\pm0.77}$ & 70.07$_{\pm0.16}$ & 61.31$_{\pm0.51}$ & \pretrainmark{}73.05$_{\pm0.43}$ & \pretrainmark{}82.20$_{\pm0.11}$ \\
 &  & MIND-EEG-Small & 43.98$_{\pm0.08}$ & 77.28$_{\pm0.95}$ & 66.83$_{\pm0.47}$ & 69.59$_{\pm0.84}$ & 61.35$_{\pm0.27}$ & \pretrainmark{}74.33$_{\pm0.73}$ & \pretrainmark{}82.71$_{\pm0.14}$ \\
 &  & MIND-EEG-Base & 47.22$_{\pm0.77}$ & 77.31$_{\pm1.04}$ & 67.29$_{\pm0.78}$ & 69.60$_{\pm0.33}$ & 61.24$_{\pm0.33}$ & \pretrainmark{}75.78$_{\pm0.80}$ & \pretrainmark{}82.74$_{\pm0.14}$ \\
 &  & MIND-EEG-Large & 52.30$_{\pm0.54}$ & 78.02$_{\pm0.63}$ & 67.14$_{\pm0.66}$ & 71.57$_{\pm0.46}$ & 61.00$_{\pm0.38}$ & \pretrainmark{}75.67$_{\pm0.30}$ & \pretrainmark{}82.64$_{\pm0.08}$ \\
 &  & UBM-Base & \pretrainmark{}\underline{52.89}$_{\pm1.35}$ & \pretrainmark{}\textbf{79.10}$_{\pm0.53}$ & \pretrainmark{}\textbf{67.93}$_{\pm0.10}$ & \pretrainmark{}71.52$_{\pm0.46}$ & 62.58$_{\pm0.31}$ & 72.36$_{\pm0.19}$ & 81.44$_{\pm0.02}$ \\
 &  & OmniEEG & 48.64$_{\pm0.28}$ & 77.39$_{\pm0.39}$ & 66.47$_{\pm0.44}$ & 71.32$_{\pm0.66}$ & 64.52$_{\pm0.45}$ & 78.40$_{\pm0.44}$ & 82.49$_{\pm0.09}$ \\
 &  & DenoLEM & 46.15$_{\pm0.35}$ & \underline{78.23}$_{\pm1.06}$ & 64.01$_{\pm1.26}$ & 70.98$_{\pm0.30}$ & 59.75$_{\pm0.43}$ & 77.90$_{\pm0.76}$ & 82.73$_{\pm0.29}$ \\
\cmidrule{2-10}
 & \multirow{20}{*}{Linear} & BENDR & 32.18$_{\pm0.41}$ & 60.46$_{\pm1.06}$ & 53.85$_{\pm1.11}$ & 61.24$_{\pm2.07}$ & 67.11$_{\pm0.76}$ & 53.22$_{\pm0.68}$ & \pretrainmark{}58.33$_{\pm0.66}$ \\
 &  & BIOT-6D & 30.88$_{\pm1.00}$ & 61.35$_{\pm2.11}$ & 63.43$_{\pm0.63}$ & 51.04$_{\pm0.12}$ & 53.19$_{\pm0.66}$ & \pretrainmark{}69.79$_{\pm0.62}$ & \pretrainmark{}73.46$_{\pm0.25}$ \\
 &  & LaBraM & 42.59$_{\pm0.27}$ & 65.05$_{\pm0.23}$ & 61.97$_{\pm0.17}$ & 67.75$_{\pm0.32}$ & 56.82$_{\pm0.60}$ & 68.84$_{\pm0.36}$ & 78.32$_{\pm0.11}$ \\
 &  & Neuro-GPT & 48.24$_{\pm1.04}$ & 75.57$_{\pm1.26}$ & 61.24$_{\pm0.50}$ & 58.70$_{\pm0.26}$ & 50.08$_{\pm0.04}$ & 70.45$_{\pm0.24}$ & \pretrainmark{}79.64$_{\pm0.15}$ \\
 &  & EEGPT & 37.37$_{\pm1.25}$ & 72.08$_{\pm2.07}$ & 63.00$_{\pm2.89}$ & 66.53$_{\pm0.05}$ & 57.26$_{\pm0.17}$ & 70.94$_{\pm0.69}$ & 77.51$_{\pm0.09}$ \\
 &  & CBraMod & 41.45$_{\pm0.50}$ & 69.27$_{\pm0.55}$ & 59.93$_{\pm0.29}$ & 58.63$_{\pm0.54}$ & 53.31$_{\pm0.14}$ & 75.21$_{\pm0.52}$ & \pretrainmark{}78.04$_{\pm0.04}$ \\
 &  & TFM & 28.34$_{\pm0.30}$ & 50.97$_{\pm1.13}$ & 53.43$_{\pm0.53}$ & 51.56$_{\pm0.51}$ & 51.93$_{\pm0.63}$ & \pretrainmark{}56.83$_{\pm0.75}$ & \pretrainmark{}68.25$_{\pm0.09}$ \\
 &  & BrainOmni-Tiny & 39.78$_{\pm0.36}$ & 66.05$_{\pm0.53}$ & 61.54$_{\pm0.54}$ & 61.34$_{\pm0.42}$ & 51.33$_{\pm0.14}$ & --- & 77.03$_{\pm0.37}$ \\
 &  & BrainOmni-Base & 39.63$_{\pm0.58}$ & 67.48$_{\pm0.25}$ & 60.38$_{\pm0.19}$ & 69.50$_{\pm0.69}$ & 58.93$_{\pm0.43}$ & --- & 79.32$_{\pm0.30}$ \\
 &  & EEGMamba & 34.32$_{\pm0.20}$ & 61.94$_{\pm0.31}$ & 56.38$_{\pm0.27}$ & 74.13$_{\pm0.30}$ & 63.65$_{\pm0.11}$ & 71.81$_{\pm0.26}$ & \pretrainmark{}78.24$_{\pm0.04}$ \\
 &  & SingLEM & 33.42$_{\pm0.22}$ & 63.69$_{\pm0.36}$ & 54.08$_{\pm0.20}$ & 72.52$_{\pm0.05}$ & 61.89$_{\pm0.03}$ & 50.50$_{\pm0.11}$ & 51.53$_{\pm0.13}$ \\
 &  & LUNA-Base & 29.21$_{\pm0.57}$ & 51.10$_{\pm0.65}$ & 56.72$_{\pm0.41}$ & 52.16$_{\pm0.50}$ & 49.99$_{\pm0.02}$ & 67.43$_{\pm0.45}$ & \pretrainmark{}75.88$_{\pm0.17}$ \\
 &  & REVE-Base & 30.70$_{\pm0.28}$ & \pretrainmark{}60.15$_{\pm0.52}$ & \pretrainmark{}60.36$_{\pm1.13}$ & \pretrainmark{}63.31$_{\pm0.25}$ & \pretrainmark{}56.71$_{\pm0.11}$ & 73.19$_{\pm0.68}$ & 81.73$_{\pm0.12}$ \\
 &  & MIND-EEG-Tiny & 30.79$_{\pm0.30}$ & 57.15$_{\pm0.78}$ & 57.51$_{\pm0.14}$ & 64.40$_{\pm0.18}$ & 56.24$_{\pm0.18}$ & \pretrainmark{}76.82$_{\pm0.02}$ & \pretrainmark{}82.67$_{\pm0.04}$ \\
 &  & MIND-EEG-Small & 31.15$_{\pm0.05}$ & 64.79$_{\pm0.51}$ & 59.57$_{\pm0.21}$ & 65.73$_{\pm0.15}$ & 56.33$_{\pm0.23}$ & \pretrainmark{}74.64$_{\pm0.13}$ & \pretrainmark{}82.57$_{\pm0.04}$ \\
 &  & MIND-EEG-Base & 32.52$_{\pm0.38}$ & 62.35$_{\pm0.46}$ & 60.51$_{\pm0.36}$ & 67.64$_{\pm0.16}$ & 58.05$_{\pm0.05}$ & \pretrainmark{}78.34$_{\pm0.23}$ & \pretrainmark{}\underline{83.25}$_{\pm0.08}$ \\
 &  & MIND-EEG-Large & 34.00$_{\pm0.35}$ & 62.64$_{\pm0.42}$ & 61.90$_{\pm0.50}$ & 67.47$_{\pm0.12}$ & 60.10$_{\pm0.15}$ & \pretrainmark{}76.78$_{\pm0.12}$ & \pretrainmark{}\textbf{83.34}$_{\pm0.05}$ \\
 &  & UBM-Base & \pretrainmark{}34.17$_{\pm0.13}$ & \pretrainmark{}69.27$_{\pm0.20}$ & \pretrainmark{}61.74$_{\pm1.11}$ & \pretrainmark{}64.96$_{\pm0.18}$ & 57.74$_{\pm0.08}$ & 74.10$_{\pm0.18}$ & 82.21$_{\pm0.02}$ \\
 &  & OmniEEG & 36.29$_{\pm0.89}$ & 66.13$_{\pm0.43}$ & 63.75$_{\pm0.09}$ & 64.95$_{\pm0.14}$ & 59.53$_{\pm0.22}$ & 77.04$_{\pm0.63}$ & 82.64$_{\pm0.08}$ \\
 &  & DenoLEM & 41.22$_{\pm0.15}$ & 76.34$_{\pm0.07}$ & 61.79$_{\pm1.03}$ & 69.55$_{\pm0.45}$ & 64.74$_{\pm0.14}$ & 75.71$_{\pm0.38}$ & 81.91$_{\pm0.07}$ \\
\midrule
\multirow{48}{*}{\rotatebox{90}{\textit{Within-subject few-shot}}} & \multirow{8}{*}{Specialist} & Traditional ML & \textbf{60.62} & 79.20 & \underline{75.89} & 54.45 & 56.65 & 77.71$_{\pm0.35}$ & --- \\
 &  & EEGNet & 50.22$_{\pm1.14}$ & 75.53$_{\pm3.67}$ & 72.08$_{\pm0.39}$ & \textbf{68.99}$_{\pm0.51}$ & \textbf{70.91}$_{\pm1.17}$ & 88.45$_{\pm0.48}$ & --- \\
 &  & ShallowConv & 52.87$_{\pm0.88}$ & 74.52$_{\pm0.71}$ & 73.79$_{\pm0.66}$ & 57.13$_{\pm0.93}$ & 55.97$_{\pm0.20}$ & 85.81$_{\pm0.44}$ & --- \\
 &  & LMDA & 51.13$_{\pm0.76}$ & 75.11$_{\pm1.63}$ & 73.79$_{\pm1.50}$ & 60.28$_{\pm0.82}$ & 63.58$_{\pm0.30}$ & 86.80$_{\pm0.55}$ & --- \\
 &  & CNN-T & 51.27$_{\pm1.10}$ & 75.77$_{\pm0.38}$ & 71.63$_{\pm1.36}$ & 50.32$_{\pm0.52}$ & 50.23$_{\pm0.29}$ & 87.66$_{\pm0.33}$ & --- \\
 &  & Deformer & 42.21$_{\pm0.73}$ & 73.02$_{\pm2.13}$ & 70.32$_{\pm1.28}$ & 65.38$_{\pm0.32}$ & \underline{64.36}$_{\pm0.93}$ & 86.88$_{\pm0.33}$ & --- \\
 &  & Conformer & 57.19$_{\pm1.32}$ & \underline{80.17}$_{\pm0.25}$ & \textbf{77.10}$_{\pm1.49}$ & 65.43$_{\pm0.90}$ & 58.34$_{\pm0.23}$ & \textbf{91.58}$_{\pm0.34}$ & --- \\
 &  & TSception & \underline{58.68}$_{\pm0.86}$ & \textbf{80.36}$_{\pm0.65}$ & 74.35$_{\pm1.12}$ & 63.99$_{\pm0.43}$ & 51.73$_{\pm0.30}$ & \underline{90.92}$_{\pm0.74}$ & --- \\
\cmidrule{2-10}
 & \multirow{20}{*}{Full} & BENDR & 44.90$_{\pm1.31}$ & 71.70$_{\pm1.46}$ & 56.59$_{\pm0.25}$ & 59.27$_{\pm1.03}$ & 58.33$_{\pm1.00}$ & 54.14$_{\pm0.33}$ & --- \\
 &  & BIOT-6D & 48.60$_{\pm0.72}$ & 68.43$_{\pm0.42}$ & 68.43$_{\pm1.48}$ & 52.19$_{\pm0.16}$ & 52.12$_{\pm0.27}$ & \pretrainmark{}79.60$_{\pm0.51}$ & --- \\
 &  & LaBraM & 37.13$_{\pm0.92}$ & 69.76$_{\pm1.23}$ & 61.39$_{\pm0.65}$ & 60.06$_{\pm0.58}$ & 54.67$_{\pm0.67}$ & 71.31$_{\pm0.29}$ & --- \\
 &  & Neuro-GPT & 46.39$_{\pm1.92}$ & 75.25$_{\pm1.58}$ & 61.90$_{\pm0.90}$ & 55.02$_{\pm0.97}$ & 61.61$_{\pm0.14}$ & 83.09$_{\pm0.59}$ & --- \\
 &  & EEGPT & 34.99$_{\pm0.25}$ & 62.07$_{\pm0.74}$ & 59.17$_{\pm0.87}$ & 52.02$_{\pm1.14}$ & 51.93$_{\pm0.41}$ & 63.74$_{\pm0.28}$ & --- \\
 &  & CBraMod & 50.34$_{\pm1.18}$ & 77.39$_{\pm0.35}$ & 70.30$_{\pm0.72}$ & 56.85$_{\pm1.03}$ & 58.00$_{\pm0.99}$ & 88.54$_{\pm0.16}$ & --- \\
 &  & TFM & 33.30$_{\pm0.46}$ & 58.92$_{\pm2.41}$ & 55.34$_{\pm0.28}$ & 51.42$_{\pm0.87}$ & 51.21$_{\pm0.28}$ & \pretrainmark{}59.55$_{\pm0.57}$ & --- \\
 &  & BrainOmni-Tiny & 39.00$_{\pm0.19}$ & 63.30$_{\pm0.98}$ & 61.59$_{\pm1.54}$ & 57.02$_{\pm0.36}$ & 56.34$_{\pm0.33}$ & --- & --- \\
 &  & BrainOmni-Base & 37.60$_{\pm0.27}$ & 61.84$_{\pm0.76}$ & 59.86$_{\pm0.83}$ & 59.75$_{\pm1.14}$ & 56.18$_{\pm0.14}$ & --- & --- \\
 &  & EEGMamba & 38.04$_{\pm0.45}$ & 65.07$_{\pm1.86}$ & 60.24$_{\pm0.48}$ & 65.50$_{\pm0.46}$ & 61.12$_{\pm0.35}$ & 79.50$_{\pm0.42}$ & --- \\
 &  & SingLEM & 28.94$_{\pm0.73}$ & 56.75$_{\pm1.66}$ & 52.12$_{\pm0.63}$ & 57.70$_{\pm0.41}$ & 56.38$_{\pm0.28}$ & 56.70$_{\pm1.49}$ & --- \\
 &  & LUNA-Base & 31.94$_{\pm1.24}$ & 56.50$_{\pm0.74}$ & 60.36$_{\pm1.69}$ & 51.66$_{\pm0.99}$ & 50.29$_{\pm0.12}$ & 72.30$_{\pm0.26}$ & --- \\
 &  & REVE-Base & 32.10$_{\pm1.29}$ & \pretrainmark{}60.34$_{\pm0.78}$ & \pretrainmark{}58.17$_{\pm1.47}$ & \pretrainmark{}55.20$_{\pm0.31}$ & \pretrainmark{}54.29$_{\pm0.16}$ & 77.94$_{\pm1.42}$ & --- \\
 &  & MIND-EEG-Tiny & 31.90$_{\pm0.88}$ & 61.96$_{\pm1.48}$ & 56.55$_{\pm0.73}$ & 55.87$_{\pm0.23}$ & 53.73$_{\pm0.19}$ & \pretrainmark{}72.27$_{\pm1.72}$ & --- \\
 &  & MIND-EEG-Small & 33.19$_{\pm0.74}$ & 69.43$_{\pm0.97}$ & 58.49$_{\pm0.44}$ & 54.76$_{\pm1.26}$ & 53.96$_{\pm0.29}$ & \pretrainmark{}75.31$_{\pm0.89}$ & --- \\
 &  & MIND-EEG-Base & 33.50$_{\pm0.19}$ & 68.20$_{\pm0.27}$ & 59.29$_{\pm2.35}$ & 56.09$_{\pm0.43}$ & 53.93$_{\pm0.69}$ & \pretrainmark{}81.82$_{\pm1.50}$ & --- \\
 &  & MIND-EEG-Large & 36.33$_{\pm0.66}$ & 72.35$_{\pm1.32}$ & 62.32$_{\pm0.58}$ & 54.95$_{\pm1.01}$ & 53.95$_{\pm0.81}$ & \pretrainmark{}82.92$_{\pm0.52}$ & --- \\
 &  & UBM-Base & \pretrainmark{}50.93$_{\pm1.17}$ & \pretrainmark{}71.89$_{\pm0.14}$ & \pretrainmark{}70.58$_{\pm0.32}$ & \pretrainmark{}55.42$_{\pm0.46}$ & 54.79$_{\pm1.22}$ & 77.50$_{\pm0.26}$ & --- \\
 &  & OmniEEG & 48.06$_{\pm1.27}$ & 70.24$_{\pm0.10}$ & 69.76$_{\pm1.29}$ & 57.12$_{\pm0.73}$ & 53.95$_{\pm0.43}$ & 85.81$_{\pm0.50}$ & --- \\
 &  & DenoLEM & 44.21$_{\pm1.05}$ & 78.71$_{\pm0.30}$ & 68.73$_{\pm0.41}$ & 58.72$_{\pm0.69}$ & 55.50$_{\pm0.07}$ & 85.49$_{\pm0.44}$ & --- \\
\cmidrule{2-10}
 & \multirow{20}{*}{Linear} & BENDR & 31.43$_{\pm0.85}$ & 55.27$_{\pm2.40}$ & 50.95$_{\pm0.90}$ & 52.03$_{\pm0.18}$ & 51.75$_{\pm0.70}$ & 50.07$_{\pm0.18}$ & --- \\
 &  & BIOT-6D & 47.95$_{\pm0.53}$ & 67.15$_{\pm1.64}$ & 67.80$_{\pm1.21}$ & 53.03$_{\pm0.78}$ & 51.62$_{\pm0.47}$ & \pretrainmark{}73.41$_{\pm1.06}$ & --- \\
 &  & LaBraM & 35.38$_{\pm0.45}$ & 59.83$_{\pm1.22}$ & 59.74$_{\pm0.86}$ & 55.15$_{\pm0.21}$ & 52.96$_{\pm0.24}$ & 66.93$_{\pm0.88}$ & --- \\
 &  & Neuro-GPT & 49.82$_{\pm1.55}$ & 76.69$_{\pm1.35}$ & 65.60$_{\pm0.86}$ & 50.65$_{\pm0.31}$ & 50.88$_{\pm0.02}$ & 71.68$_{\pm1.57}$ & --- \\
 &  & EEGPT & 35.86$_{\pm0.54}$ & 65.88$_{\pm2.18}$ & 60.87$_{\pm2.36}$ & 53.18$_{\pm0.97}$ & 51.34$_{\pm0.18}$ & 66.71$_{\pm1.20}$ & --- \\
 &  & CBraMod & 40.74$_{\pm1.06}$ & 70.38$_{\pm0.90}$ & 60.81$_{\pm0.06}$ & 50.18$_{\pm0.15}$ & 51.43$_{\pm0.09}$ & 87.77$_{\pm0.73}$ & --- \\
 &  & TFM & 27.78$_{\pm1.05}$ & 51.30$_{\pm1.08}$ & 53.73$_{\pm1.18}$ & 51.12$_{\pm0.83}$ & 50.93$_{\pm0.36}$ & \pretrainmark{}53.32$_{\pm0.37}$ & --- \\
 &  & BrainOmni-Tiny & 40.61$_{\pm0.31}$ & 59.79$_{\pm0.60}$ & 63.21$_{\pm0.76}$ & 56.33$_{\pm0.16}$ & 52.96$_{\pm0.05}$ & --- & --- \\
 &  & BrainOmni-Base & 38.71$_{\pm0.36}$ & 59.10$_{\pm0.30}$ & 60.89$_{\pm1.07}$ & 58.37$_{\pm0.35}$ & 54.33$_{\pm0.30}$ & --- & --- \\
 &  & EEGMamba & 33.84$_{\pm0.40}$ & 59.02$_{\pm0.34}$ & 54.25$_{\pm0.65}$ & \underline{65.79}$_{\pm0.16}$ & 61.45$_{\pm0.09}$ & 82.18$_{\pm0.17}$ & --- \\
 &  & SingLEM & 29.87$_{\pm0.18}$ & 56.51$_{\pm1.27}$ & 53.75$_{\pm0.32}$ & 63.66$_{\pm0.96}$ & 58.27$_{\pm0.40}$ & 51.07$_{\pm0.11}$ & --- \\
 &  & LUNA-Base & 34.73$_{\pm0.05}$ & 55.61$_{\pm0.89}$ & 57.56$_{\pm0.18}$ & 51.42$_{\pm0.19}$ & 50.79$_{\pm0.15}$ & 71.11$_{\pm0.20}$ & --- \\
 &  & REVE-Base & 32.35$_{\pm0.34}$ & \pretrainmark{}53.08$_{\pm0.44}$ & \pretrainmark{}56.29$_{\pm0.46}$ & \pretrainmark{}54.39$_{\pm0.25}$ & \pretrainmark{}53.60$_{\pm0.28}$ & 80.96$_{\pm0.15}$ & --- \\
 &  & MIND-EEG-Tiny & 29.01$_{\pm0.11}$ & 52.33$_{\pm0.98}$ & 54.15$_{\pm0.48}$ & 56.32$_{\pm0.61}$ & 53.43$_{\pm0.25}$ & \pretrainmark{}79.73$_{\pm0.04}$ & --- \\
 &  & MIND-EEG-Small & 29.38$_{\pm0.59}$ & 55.69$_{\pm0.84}$ & 55.14$_{\pm0.76}$ & 55.86$_{\pm0.15}$ & 54.17$_{\pm0.22}$ & \pretrainmark{}77.22$_{\pm0.32}$ & --- \\
 &  & MIND-EEG-Base & 30.34$_{\pm1.17}$ & 59.53$_{\pm1.06}$ & 56.13$_{\pm0.42}$ & 56.02$_{\pm0.65}$ & 53.23$_{\pm0.18}$ & \pretrainmark{}83.97$_{\pm0.31}$ & --- \\
 &  & MIND-EEG-Large & 31.05$_{\pm0.25}$ & 62.59$_{\pm1.50}$ & 56.71$_{\pm0.30}$ & 55.94$_{\pm0.32}$ & 53.41$_{\pm0.12}$ & \pretrainmark{}85.23$_{\pm0.40}$ & --- \\
 &  & UBM-Base & \pretrainmark{}40.50$_{\pm0.17}$ & \pretrainmark{}61.96$_{\pm0.60}$ & \pretrainmark{}64.60$_{\pm0.61}$ & \pretrainmark{}56.85$_{\pm0.29}$ & 53.18$_{\pm0.17}$ & 82.28$_{\pm0.11}$ & --- \\
 &  & OmniEEG & 45.37$_{\pm0.15}$ & 64.32$_{\pm0.05}$ & 67.38$_{\pm0.08}$ & 56.72$_{\pm0.51}$ & 53.86$_{\pm0.08}$ & 87.68$_{\pm0.04}$ & --- \\
 &  & DenoLEM & 45.15$_{\pm0.16}$ & 77.20$_{\pm0.13}$ & 68.67$_{\pm0.07}$ & 55.70$_{\pm0.98}$ & 55.80$_{\pm0.68}$ & 85.73$_{\pm0.07}$ & --- \\
\bottomrule
\end{tabular*}
\end{table*}

\begin{table*}[p]
\centering
\caption{Balanced accuracy (\%, $\uparrow$) for the first four datasets, two-way accuracy (\%, $\uparrow$) for Things-EEG2, and RMSE ($\downarrow$) for SEED-VIG. Notation follows Table~\ref{tab:bench_1}.}
\label{tab:bench_2}
\fontsize{6.8}{6.8}\selectfont
\setlength{\tabcolsep}{1.65pt}
\renewcommand{\arraystretch}{0.93}
\setlength{\aboverulesep}{1.0pt}
\setlength{\belowrulesep}{1.25pt}
\newcommand{\pretrainmark}{\raisebox{0.53ex}[0pt][0pt]{$\scriptstyle\ddagger$}}
\begin{tabular*}{\textwidth}{@{\extracolsep{\fill}}ccl*{6}{c}@{}}
\toprule
Protocol & Group & Method & Sleep-EDFx & SEED & Nakanishi2015 & EEGMat & Things-EEG2 & SEED-VIG \\
\midrule
\multirow{48}{*}{\rotatebox{90}{\textit{Cross-subject}}} & \multirow{8}{*}{Specialist} & Traditional ML & 51.78$_{\pm0.22}$ & 48.91 & 94.07 & 67.41 & --- & 0.2489 \\
 &  & EEGNet & 73.75$_{\pm0.19}$ & 48.57$_{\pm1.34}$ & \underline{95.88}$_{\pm0.18}$ & 66.60$_{\pm0.63}$ & 74.42$_{\pm3.67}$ & 0.2561$_{\pm0.0092}$ \\
 &  & ShallowConv & 74.86$_{\pm0.42}$ & 53.41$_{\pm0.12}$ & 69.61$_{\pm0.86}$ & 72.22$_{\pm1.24}$ & 72.03$_{\pm0.38}$ & 0.2290$_{\pm0.0029}$ \\
 &  & LMDA & 74.58$_{\pm0.34}$ & 50.12$_{\pm0.43}$ & 85.12$_{\pm0.94}$ & 67.47$_{\pm1.21}$ & \underline{78.72}$_{\pm0.86}$ & 0.2389$_{\pm0.0029}$ \\
 &  & CNN-T & 75.74$_{\pm0.48}$ & 44.56$_{\pm1.40}$ & 46.34$_{\pm0.34}$ & 70.77$_{\pm2.49}$ & 59.05$_{\pm2.13}$ & 0.2556$_{\pm0.0140}$ \\
 &  & Deformer & \textbf{78.73}$_{\pm0.09}$ & 51.05$_{\pm0.97}$ & \textbf{97.18}$_{\pm0.13}$ & 71.73$_{\pm0.37}$ & 78.47$_{\pm0.65}$ & 0.2512$_{\pm0.0053}$ \\
 &  & Conformer & 68.40$_{\pm2.87}$ & 48.76$_{\pm1.23}$ & 91.34$_{\pm1.34}$ & 70.49$_{\pm0.93}$ & 64.00$_{\pm0.91}$ & 0.2405$_{\pm0.0044}$ \\
 &  & TSception & \underline{76.41}$_{\pm0.43}$ & 41.82$_{\pm0.79}$ & 60.51$_{\pm0.88}$ & 74.10$_{\pm0.04}$ & 63.33$_{\pm1.47}$ & 0.2302$_{\pm0.0019}$ \\
\cmidrule{2-9}
 & \multirow{20}{*}{Full} & BENDR & 71.45$_{\pm0.43}$ & 52.50$_{\pm0.85}$ & 92.94$_{\pm0.30}$ & 54.32$_{\pm0.71}$ & 71.47$_{\pm0.39}$ & 0.2412$_{\pm0.0025}$ \\
 &  & BIOT-6D & 66.35$_{\pm0.23}$ & 49.04$_{\pm0.90}$ & 72.35$_{\pm3.04}$ & 70.77$_{\pm1.49}$ & 50.57$_{\pm0.22}$ & 0.2374$_{\pm0.0033}$ \\
 &  & LaBraM & 63.56$_{\pm0.03}$ & \pretrainmark{}52.23$_{\pm0.92}$ & 79.18$_{\pm0.73}$ & 65.74$_{\pm1.61}$ & 75.15$_{\pm0.93}$ & 0.2281$_{\pm0.0035}$ \\
 &  & Neuro-GPT & 59.09$_{\pm0.25}$ & 49.67$_{\pm0.38}$ & 87.35$_{\pm0.40}$ & 72.62$_{\pm1.35}$ & \textbf{80.28}$_{\pm1.08}$ & 0.2509$_{\pm0.0055}$ \\
 &  & EEGPT & 62.93$_{\pm1.06}$ & \pretrainmark{}48.74$_{\pm3.41}$ & 88.31$_{\pm3.30}$ & 58.02$_{\pm1.02}$ & 74.90$_{\pm1.35}$ & 0.2402$_{\pm0.0025}$ \\
 &  & CBraMod & 72.30$_{\pm0.18}$ & 53.61$_{\pm0.61}$ & 85.39$_{\pm0.60}$ & 68.43$_{\pm0.72}$ & 75.88$_{\pm0.89}$ & 0.2718$_{\pm0.0019}$ \\
 &  & TFM & 67.38$_{\pm0.25}$ & 36.66$_{\pm0.26}$ & 12.84$_{\pm0.68}$ & 63.02$_{\pm1.95}$ & 50.48$_{\pm0.45}$ & 0.2283$_{\pm0.0026}$ \\
 &  & BrainOmni-Tiny & --- & 38.02$_{\pm0.03}$ & 78.33$_{\pm0.23}$ & 57.50$_{\pm0.80}$ & 66.83$_{\pm1.16}$ & 0.2434$_{\pm0.0003}$ \\
 &  & BrainOmni-Base & --- & 44.72$_{\pm0.18}$ & 50.88$_{\pm1.99}$ & 51.51$_{\pm0.76}$ & 67.13$_{\pm0.39}$ & 0.2549$_{\pm0.0055}$ \\
 &  & EEGMamba & 66.68$_{\pm0.42}$ & 52.19$_{\pm0.04}$ & 70.08$_{\pm0.94}$ & 49.97$_{\pm0.04}$ & 74.48$_{\pm0.12}$ & 0.2297$_{\pm0.0010}$ \\
 &  & SingLEM & 67.23$_{\pm0.48}$ & 50.16$_{\pm1.48}$ & 33.54$_{\pm1.23}$ & 49.85$_{\pm0.16}$ & 61.97$_{\pm4.80}$ & 0.2349$_{\pm0.0004}$ \\
 &  & LUNA-Base & 71.03$_{\pm0.36}$ & 49.96$_{\pm0.35}$ & 8.52$_{\pm0.22}$ & 50.00$_{\pm0.00}$ & 63.68$_{\pm0.55}$ & 0.2342$_{\pm0.0043}$ \\
 &  & REVE-Base & 70.93$_{\pm0.36}$ & 57.76$_{\pm0.56}$ & \pretrainmark{}85.97$_{\pm0.99}$ & 76.33$_{\pm1.49}$ & \pretrainmark{}73.47$_{\pm0.89}$ & 0.2147$_{\pm0.0022}$ \\
 &  & MIND-EEG-Tiny & \pretrainmark{}72.36$_{\pm0.35}$ & 57.82$_{\pm0.19}$ & 66.07$_{\pm0.98}$ & 71.85$_{\pm1.51}$ & 70.92$_{\pm0.21}$ & 0.2021$_{\pm0.0015}$ \\
 &  & MIND-EEG-Small & \pretrainmark{}72.76$_{\pm0.18}$ & 59.46$_{\pm0.30}$ & 74.79$_{\pm1.55}$ & 75.65$_{\pm0.79}$ & 72.15$_{\pm0.32}$ & 0.2032$_{\pm0.0010}$ \\
 &  & MIND-EEG-Base & \pretrainmark{}72.48$_{\pm0.10}$ & 59.05$_{\pm0.55}$ & 81.69$_{\pm0.25}$ & 75.49$_{\pm1.43}$ & 72.22$_{\pm0.37}$ & 0.2029$_{\pm0.0015}$ \\
 &  & MIND-EEG-Large & \pretrainmark{}72.85$_{\pm0.55}$ & \underline{59.82}$_{\pm0.80}$ & 86.89$_{\pm0.23}$ & 75.99$_{\pm0.61}$ & 71.95$_{\pm0.54}$ & 0.2008$_{\pm0.0018}$ \\
 &  & UBM-Base & 74.14$_{\pm0.48}$ & 56.55$_{\pm0.67}$ & \pretrainmark{}91.15$_{\pm0.39}$ & 76.42$_{\pm0.51}$ & \pretrainmark{}72.48$_{\pm1.31}$ & \textbf{0.1961}$_{\pm0.0011}$ \\
 &  & OmniEEG & 73.41$_{\pm0.50}$ & \textbf{61.16}$_{\pm0.81}$ & 81.32$_{\pm0.61}$ & \textbf{77.72}$_{\pm0.74}$ & 73.42$_{\pm0.91}$ & \underline{0.2001}$_{\pm0.0029}$ \\
 &  & DenoLEM & 70.81$_{\pm0.41}$ & 55.19$_{\pm0.97}$ & 57.72$_{\pm0.31}$ & 75.80$_{\pm0.37}$ & 68.48$_{\pm1.10}$ & 0.2151$_{\pm0.0014}$ \\
\cmidrule{2-9}
 & \multirow{20}{*}{Linear} & BENDR & 54.78$_{\pm0.12}$ & 34.69$_{\pm0.10}$ & 57.61$_{\pm4.18}$ & 51.51$_{\pm1.57}$ & 54.87$_{\pm0.75}$ & 0.3068$_{\pm0.0017}$ \\
 &  & BIOT-6D & 60.59$_{\pm0.19}$ & 51.08$_{\pm0.77}$ & 68.31$_{\pm3.34}$ & 66.45$_{\pm1.24}$ & 48.35$_{\pm3.15}$ & 0.2349$_{\pm0.0011}$ \\
 &  & LaBraM & 62.73$_{\pm0.24}$ & \pretrainmark{}52.46$_{\pm0.05}$ & 53.27$_{\pm0.83}$ & 64.48$_{\pm0.56}$ & 59.65$_{\pm1.31}$ & 0.2334$_{\pm0.0010}$ \\
 &  & Neuro-GPT & 57.95$_{\pm0.58}$ & 49.67$_{\pm0.38}$ & 72.39$_{\pm1.75}$ & 68.58$_{\pm1.89}$ & 66.20$_{\pm0.99}$ & 0.2443$_{\pm0.0035}$ \\
 &  & EEGPT & 55.67$_{\pm0.87}$ & \pretrainmark{}50.04$_{\pm1.03}$ & 85.47$_{\pm4.26}$ & 59.38$_{\pm0.53}$ & 66.42$_{\pm0.49}$ & 0.2335$_{\pm0.0043}$ \\
 &  & CBraMod & 52.56$_{\pm0.30}$ & 51.83$_{\pm0.07}$ & 17.41$_{\pm0.28}$ & 60.34$_{\pm0.27}$ & 75.80$_{\pm1.19}$ & 0.2765$_{\pm0.0020}$ \\
 &  & TFM & 56.95$_{\pm0.46}$ & 35.28$_{\pm0.04}$ & 10.88$_{\pm0.58}$ & 62.44$_{\pm0.09}$ & 49.43$_{\pm0.95}$ & 0.2417$_{\pm0.0004}$ \\
 &  & BrainOmni-Tiny & --- & 44.27$_{\pm0.11}$ & 73.77$_{\pm0.66}$ & 62.50$_{\pm0.50}$ & 60.75$_{\pm0.25}$ & 0.2447$_{\pm0.0012}$ \\
 &  & BrainOmni-Base & --- & 44.06$_{\pm0.26}$ & 24.94$_{\pm0.15}$ & 50.40$_{\pm0.69}$ & 63.85$_{\pm0.95}$ & 0.2360$_{\pm0.0032}$ \\
 &  & EEGMamba & 51.96$_{\pm0.13}$ & 51.90$_{\pm0.15}$ & 17.82$_{\pm0.03}$ & 50.06$_{\pm0.09}$ & 73.40$_{\pm0.29}$ & 0.2343$_{\pm0.0002}$ \\
 &  & SingLEM & 34.77$_{\pm0.13}$ & 35.69$_{\pm0.04}$ & 17.90$_{\pm0.22}$ & 50.40$_{\pm0.43}$ & 63.12$_{\pm0.48}$ & 0.2632$_{\pm0.0006}$ \\
 &  & LUNA-Base & 58.14$_{\pm0.22}$ & 42.77$_{\pm0.22}$ & 9.34$_{\pm0.34}$ & 49.97$_{\pm0.39}$ & 49.20$_{\pm0.32}$ & 0.2367$_{\pm0.0013}$ \\
 &  & REVE-Base & 69.40$_{\pm0.35}$ & 49.85$_{\pm0.44}$ & \pretrainmark{}42.30$_{\pm0.15}$ & 71.08$_{\pm0.23}$ & \pretrainmark{}60.92$_{\pm0.77}$ & 0.2323$_{\pm0.0078}$ \\
 &  & MIND-EEG-Tiny & \pretrainmark{}74.08$_{\pm0.36}$ & 50.22$_{\pm0.19}$ & 44.88$_{\pm0.23}$ & 69.72$_{\pm0.35}$ & 56.60$_{\pm0.68}$ & 0.2339$_{\pm0.0040}$ \\
 &  & MIND-EEG-Small & \pretrainmark{}74.32$_{\pm0.38}$ & 50.09$_{\pm0.05}$ & 43.52$_{\pm0.15}$ & 70.22$_{\pm0.39}$ & 56.77$_{\pm0.21}$ & 0.2398$_{\pm0.0034}$ \\
 &  & MIND-EEG-Base & \pretrainmark{}74.64$_{\pm0.47}$ & 49.94$_{\pm0.51}$ & 48.29$_{\pm0.28}$ & 73.70$_{\pm0.23}$ & 57.00$_{\pm0.64}$ & 0.2252$_{\pm0.0024}$ \\
 &  & MIND-EEG-Large & \pretrainmark{}75.66$_{\pm0.38}$ & 52.93$_{\pm0.19}$ & 48.27$_{\pm0.58}$ & 71.70$_{\pm0.31}$ & 57.92$_{\pm0.42}$ & 0.2237$_{\pm0.0016}$ \\
 &  & UBM-Base & 72.60$_{\pm0.41}$ & 54.52$_{\pm0.22}$ & \pretrainmark{}37.80$_{\pm0.38}$ & 73.43$_{\pm1.55}$ & \pretrainmark{}56.03$_{\pm0.90}$ & 0.2207$_{\pm0.0021}$ \\
 &  & OmniEEG & 76.25$_{\pm0.39}$ & 59.34$_{\pm0.23}$ & 43.09$_{\pm0.09}$ & 73.67$_{\pm0.23}$ & 55.77$_{\pm0.27}$ & 0.2141$_{\pm0.0008}$ \\
 &  & DenoLEM & 75.55$_{\pm0.46}$ & 52.90$_{\pm0.61}$ & 36.60$_{\pm0.15}$ & \underline{76.91}$_{\pm0.34}$ & 63.15$_{\pm0.60}$ & 0.2260$_{\pm0.0029}$ \\
\midrule
\multirow{48}{*}{\rotatebox{90}{\textit{Within-subject few-shot}}} & \multirow{8}{*}{Specialist} & Traditional ML & 59.00 & 53.38 & \textbf{98.77} & 95.60 & --- & 0.1764$_{\pm0.0013}$ \\
 &  & EEGNet & 48.29$_{\pm0.54}$ & 52.12$_{\pm0.47}$ & 66.67$_{\pm4.00}$ & 60.57$_{\pm1.29}$ & \textbf{89.25}$_{\pm0.60}$ & 0.2082$_{\pm0.0045}$ \\
 &  & ShallowConv & 55.29$_{\pm0.49}$ & 51.97$_{\pm0.26}$ & 51.23$_{\pm2.02}$ & 69.37$_{\pm1.43}$ & 64.52$_{\pm0.56}$ & 0.3839$_{\pm0.0063}$ \\
 &  & LMDA & 46.75$_{\pm2.12}$ & 53.20$_{\pm1.39}$ & 49.49$_{\pm1.96}$ & 54.78$_{\pm0.22}$ & 84.53$_{\pm0.94}$ & 0.2027$_{\pm0.0110}$ \\
 &  & CNN-T & 64.77$_{\pm0.61}$ & 51.95$_{\pm1.06}$ & 61.63$_{\pm1.19}$ & 51.08$_{\pm0.95}$ & 57.50$_{\pm0.94}$ & 0.1538$_{\pm0.0100}$ \\
 &  & Deformer & 52.26$_{\pm0.38}$ & 52.19$_{\pm0.30}$ & 71.60$_{\pm1.90}$ & 52.01$_{\pm0.39}$ & 82.95$_{\pm0.72}$ & 0.2902$_{\pm0.0167}$ \\
 &  & Conformer & 63.31$_{\pm0.48}$ & 55.67$_{\pm1.63}$ & 41.36$_{\pm3.07}$ & 68.33$_{\pm1.71}$ & 59.90$_{\pm0.19}$ & 0.1421$_{\pm0.0034}$ \\
 &  & TSception & 60.31$_{\pm0.29}$ & 52.70$_{\pm1.21}$ & 72.74$_{\pm2.79}$ & 89.12$_{\pm0.95}$ & 63.23$_{\pm0.86}$ & 0.1851$_{\pm0.0063}$ \\
\cmidrule{2-9}
 & \multirow{20}{*}{Full} & BENDR & 37.34$_{\pm0.24}$ & 41.03$_{\pm0.54}$ & \underline{85.91}$_{\pm0.29}$ & 52.16$_{\pm0.22}$ & 65.85$_{\pm0.49}$ & 0.2436$_{\pm0.0023}$ \\
 &  & BIOT-6D & 61.75$_{\pm0.48}$ & 48.41$_{\pm0.56}$ & 84.67$_{\pm1.48}$ & 86.11$_{\pm3.16}$ & 49.22$_{\pm2.46}$ & 0.2230$_{\pm0.0414}$ \\
 &  & LaBraM & 35.99$_{\pm0.23}$ & \pretrainmark{}47.00$_{\pm0.92}$ & 77.88$_{\pm2.14}$ & 65.74$_{\pm1.50}$ & 83.75$_{\pm0.74}$ & 0.1956$_{\pm0.0017}$ \\
 &  & Neuro-GPT & 54.50$_{\pm0.29}$ & 55.90$_{\pm0.09}$ & 76.44$_{\pm1.48}$ & 71.22$_{\pm3.69}$ & 81.02$_{\pm1.10}$ & 0.1880$_{\pm0.0035}$ \\
 &  & EEGPT & 56.38$_{\pm0.16}$ & \pretrainmark{}40.48$_{\pm0.44}$ & 75.72$_{\pm8.11}$ & 65.59$_{\pm2.51}$ & 64.35$_{\pm1.28}$ & 0.1990$_{\pm0.0007}$ \\
 &  & CBraMod & 57.72$_{\pm0.08}$ & 55.82$_{\pm0.39}$ & 62.35$_{\pm1.15}$ & 79.32$_{\pm1.15}$ & 84.83$_{\pm0.43}$ & 0.2051$_{\pm0.0036}$ \\
 &  & TFM & 58.82$_{\pm0.14}$ & 35.40$_{\pm0.15}$ & 11.73$_{\pm1.26}$ & 77.55$_{\pm0.95}$ & 50.40$_{\pm0.55}$ & 0.2208$_{\pm0.0058}$ \\
 &  & BrainOmni-Tiny & --- & 46.74$_{\pm0.39}$ & 82.00$_{\pm0.52}$ & 58.72$_{\pm0.79}$ & 67.95$_{\pm0.25}$ & 0.2146$_{\pm0.0089}$ \\
 &  & BrainOmni-Base & --- & 44.41$_{\pm0.12}$ & 52.88$_{\pm1.29}$ & 51.08$_{\pm1.86}$ & 67.70$_{\pm0.21}$ & 0.1923$_{\pm0.0062}$ \\
 &  & EEGMamba & 61.50$_{\pm0.62}$ & 51.33$_{\pm0.27}$ & 44.03$_{\pm0.15}$ & 50.08$_{\pm0.11}$ & \underline{86.12}$_{\pm0.65}$ & 0.1774$_{\pm0.0018}$ \\
 &  & SingLEM & 29.71$_{\pm1.75}$ & 47.01$_{\pm2.01}$ & 33.02$_{\pm2.63}$ & 50.46$_{\pm0.19}$ & 52.00$_{\pm1.27}$ & 0.2271$_{\pm0.0021}$ \\
 &  & LUNA-Base & 66.02$_{\pm0.06}$ & 46.06$_{\pm0.68}$ & 8.95$_{\pm0.50}$ & 50.62$_{\pm0.44}$ & 51.87$_{\pm0.80}$ & 0.1676$_{\pm0.0034}$ \\
 &  & REVE-Base & 62.44$_{\pm0.20}$ & 56.84$_{\pm0.74}$ & \pretrainmark{}72.43$_{\pm2.17}$ & 87.19$_{\pm0.29}$ & \pretrainmark{}78.57$_{\pm1.38}$ & 0.1751$_{\pm0.0089}$ \\
 &  & MIND-EEG-Tiny & \pretrainmark{}62.23$_{\pm0.24}$ & 54.75$_{\pm0.99}$ & 59.98$_{\pm3.04}$ & 76.39$_{\pm0.38}$ & 76.38$_{\pm0.32}$ & 0.1587$_{\pm0.0024}$ \\
 &  & MIND-EEG-Small & \pretrainmark{}64.47$_{\pm0.03}$ & 56.58$_{\pm0.58}$ & 54.63$_{\pm0.91}$ & 84.03$_{\pm0.87}$ & 76.95$_{\pm0.78}$ & 0.1663$_{\pm0.0031}$ \\
 &  & MIND-EEG-Base & \pretrainmark{}64.70$_{\pm0.24}$ & 55.83$_{\pm0.78}$ & 69.34$_{\pm0.81}$ & 87.04$_{\pm1.80}$ & 77.00$_{\pm0.23}$ & 0.2736$_{\pm0.0651}$ \\
 &  & MIND-EEG-Large & \pretrainmark{}66.16$_{\pm0.13}$ & 57.08$_{\pm1.14}$ & 63.68$_{\pm1.79}$ & 87.96$_{\pm1.36}$ & 77.73$_{\pm0.30}$ & 0.2731$_{\pm0.0578}$ \\
 &  & UBM-Base & 65.03$_{\pm0.10}$ & 57.49$_{\pm0.38}$ & \pretrainmark{}80.97$_{\pm1.89}$ & 87.35$_{\pm0.76}$ & \pretrainmark{}83.50$_{\pm0.42}$ & \underline{0.1181}$_{\pm0.0011}$ \\
 &  & OmniEEG & 67.01$_{\pm0.08}$ & \textbf{59.85}$_{\pm0.57}$ & 71.91$_{\pm0.76}$ & 96.91$_{\pm0.11}$ & 80.57$_{\pm0.18}$ & 0.1206$_{\pm0.0012}$ \\
 &  & DenoLEM & 63.52$_{\pm0.08}$ & 54.42$_{\pm0.45}$ & 65.02$_{\pm1.27}$ & \underline{98.46}$_{\pm0.11}$ & 76.72$_{\pm0.78}$ & \textbf{0.1175}$_{\pm0.0014}$ \\
\cmidrule{2-9}
 & \multirow{20}{*}{Linear} & BENDR & 21.58$_{\pm0.06}$ & 34.00$_{\pm0.16}$ & 29.12$_{\pm2.45}$ & 49.46$_{\pm1.52}$ & 56.87$_{\pm1.17}$ & 0.2271$_{\pm0.0015}$ \\
 &  & BIOT-6D & 59.42$_{\pm0.10}$ & 48.10$_{\pm0.65}$ & 78.19$_{\pm5.09}$ & 77.08$_{\pm3.95}$ & 51.83$_{\pm0.53}$ & 0.2937$_{\pm0.0419}$ \\
 &  & LaBraM & 49.20$_{\pm0.10}$ & \pretrainmark{}49.46$_{\pm0.14}$ & 66.98$_{\pm0.50}$ & 70.22$_{\pm2.94}$ & 60.67$_{\pm0.47}$ & 0.1935$_{\pm0.0020}$ \\
 &  & Neuro-GPT & 49.69$_{\pm0.62}$ & 52.03$_{\pm0.10}$ & 52.67$_{\pm1.24}$ & 70.60$_{\pm1.43}$ & 65.37$_{\pm0.33}$ & 0.2015$_{\pm0.0051}$ \\
 &  & EEGPT & 61.99$_{\pm0.47}$ & \pretrainmark{}42.90$_{\pm0.42}$ & 77.78$_{\pm3.81}$ & 67.05$_{\pm1.22}$ & 66.30$_{\pm1.97}$ & 0.2004$_{\pm0.0062}$ \\
 &  & CBraMod & 41.33$_{\pm0.26}$ & 52.32$_{\pm0.39}$ & 24.28$_{\pm1.77}$ & 60.49$_{\pm2.25}$ & 81.67$_{\pm0.38}$ & 0.1895$_{\pm0.0075}$ \\
 &  & TFM & 49.56$_{\pm0.26}$ & 34.28$_{\pm0.44}$ & 10.08$_{\pm1.72}$ & 58.26$_{\pm6.15}$ & 49.77$_{\pm1.25}$ & 0.2208$_{\pm0.0058}$ \\
 &  & BrainOmni-Tiny & --- & 43.54$_{\pm0.14}$ & 51.95$_{\pm1.39}$ & 59.41$_{\pm1.22}$ & 63.77$_{\pm0.50}$ & 0.2202$_{\pm0.0035}$ \\
 &  & BrainOmni-Base & --- & 43.62$_{\pm0.15}$ & 23.56$_{\pm2.52}$ & 52.16$_{\pm1.47}$ & 63.27$_{\pm0.72}$ & 0.1861$_{\pm0.0031}$ \\
 &  & EEGMamba & 46.30$_{\pm0.18}$ & 49.36$_{\pm0.03}$ & 20.99$_{\pm0.50}$ & 50.15$_{\pm0.22}$ & 78.50$_{\pm0.33}$ & 0.1712$_{\pm0.0014}$ \\
 &  & SingLEM & 22.51$_{\pm0.24}$ & 34.62$_{\pm0.05}$ & 19.14$_{\pm0.91}$ & 49.69$_{\pm1.42}$ & 75.90$_{\pm0.53}$ & 0.2752$_{\pm0.0075}$ \\
 &  & LUNA-Base & 61.99$_{\pm0.07}$ & 42.27$_{\pm0.19}$ & 9.47$_{\pm1.72}$ & 50.08$_{\pm0.11}$ & 50.43$_{\pm0.56}$ & 0.1654$_{\pm0.0009}$ \\
 &  & REVE-Base & 64.28$_{\pm0.01}$ & 51.16$_{\pm0.22}$ & \pretrainmark{}53.09$_{\pm1.10}$ & 80.32$_{\pm0.87}$ & \pretrainmark{}61.20$_{\pm0.40}$ & 0.1696$_{\pm0.0020}$ \\
 &  & MIND-EEG-Tiny & \pretrainmark{}67.40$_{\pm0.03}$ & 50.58$_{\pm0.12}$ & 61.73$_{\pm0.25}$ & 67.52$_{\pm1.89}$ & 58.60$_{\pm1.07}$ & 0.1703$_{\pm0.0004}$ \\
 &  & MIND-EEG-Small & \pretrainmark{}67.51$_{\pm0.03}$ & 50.29$_{\pm0.05}$ & 56.69$_{\pm0.52}$ & 64.81$_{\pm0.50}$ & 58.65$_{\pm0.72}$ & 0.1746$_{\pm0.0013}$ \\
 &  & MIND-EEG-Base & \pretrainmark{}66.97$_{\pm0.18}$ & 51.96$_{\pm0.14}$ & 69.44$_{\pm0.67}$ & 78.47$_{\pm1.05}$ & 58.70$_{\pm0.36}$ & 0.2841$_{\pm0.0018}$ \\
 &  & MIND-EEG-Large & \pretrainmark{}68.50$_{\pm0.18}$ & 53.42$_{\pm0.18}$ & 61.93$_{\pm0.29}$ & 82.33$_{\pm0.58}$ & 59.22$_{\pm0.52}$ & 0.2566$_{\pm0.0053}$ \\
 &  & UBM-Base & \underline{68.63}$_{\pm0.03}$ & 55.57$_{\pm0.11}$ & \pretrainmark{}46.91$_{\pm0.25}$ & 88.35$_{\pm0.39}$ & \pretrainmark{}56.67$_{\pm1.12}$ & 0.1342$_{\pm0.0005}$ \\
 &  & OmniEEG & \textbf{69.78}$_{\pm0.02}$ & \underline{59.72}$_{\pm0.14}$ & 59.36$_{\pm0.15}$ & 96.53$_{\pm0.19}$ & 58.47$_{\pm0.33}$ & 0.1259$_{\pm0.0006}$ \\
 &  & DenoLEM & 66.07$_{\pm0.03}$ & 54.35$_{\pm0.05}$ & 55.97$_{\pm0.38}$ & \textbf{99.15}$_{\pm0.11}$ & 69.52$_{\pm0.31}$ & 0.1233$_{\pm0.0006}$ \\
\bottomrule
\end{tabular*}
\end{table*}

\subsection{Evaluation Metrics}
\label{sec:analysis}

\subsubsection{Task Metrics}

We used balanced accuracy (BCA), defined as the mean
recall across classes, for classification and root mean
squared error (RMSE) for vigilance estimation on SEED-VIG.
For Things-EEG2, we computed two-way matching accuracy
by comparing the cosine similarities of the predicted
embedding to the target image embedding and a distractor
embedding. Each distractor was randomly sampled from
a different class within the same test fold, with the
pairings fixed for each seed. Both accuracy measures
were expressed as percentages.

\subsubsection{Overall Ranking}

For the 8 newly evaluated EEG-FMs, we first averaged
scores across folds with equal weights and then computed
the mean and population standard deviation across three
random seeds. Tables~\ref{tab:bench_1} and~\ref{tab:bench_2}
report the results of \emph{Full} and \emph{Linear}
separately. We ranked each method within each setting
using the better of the two strategies when both were
available. The overall ranking was determined by the
mean rank across all available settings for each method. We also computed mean ranks among the 20 EEG-FMs
separately for \emph{Full} and \emph{Linear}, as shown
in Fig.~\ref{fig:ubm_overview}.

\begin{figure*}[!t]
\centering
\includegraphics[width=0.98\textwidth]{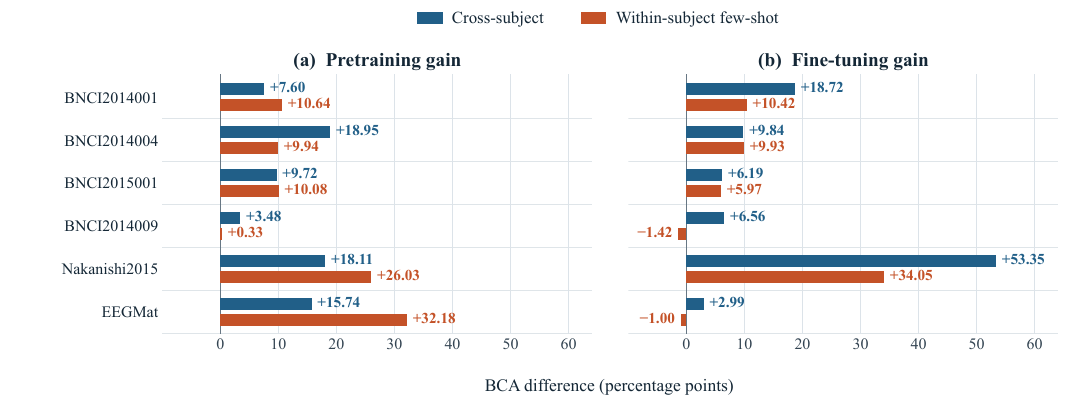}
\caption{Differences in mean BCA for UBM-Base (percentage points).
(a) Pretrained minus randomly initialized encoder, both frozen.
(b) Full fine-tuning minus linear probing, both initialized
from the same pretrained model.}
\label{fig:ubm_probe_gains}
\end{figure*}

\subsection{Results and Analysis}
\label{sec:results}

\subsubsection{Overall Performance}

As shown in Fig.~\ref{fig:ubm_overview}, OmniEEG achieved
the best mean rank among the 20 EEG-FMs under full
fine-tuning (4.64), whereas DenoLEM ranked first under
linear probing (4.36). OmniEEG ranked second under linear
probing (5.00), and DenoLEM tied with CBraMod for fourth
under full fine-tuning (7.24).

When the better score of the two adaptation strategies
was used in each setting, UBM-Base achieved the best
overall mean rank among the 20 EEG-FMs (4.64), followed
by OmniEEG (4.72), DenoLEM (6.48), and MIND-EEG-Large
(6.80). In five of the 25 settings, all four models
outperformed every method in the original
EEG-FM-Compass benchmark~\cite{compass}.

Including the eight specialist approaches reversed the
top two positions (Table~\ref{tab:overall_rank}).
OmniEEG ranked first (7.32), followed by UBM-Base (7.56),
DenoLEM (9.32), and MIND-EEG-Large (10.12). This reversal was primarily
attributable to CHB-MIT, where four specialists ranked
between OmniEEG and UBM-Base under each protocol.

Among all 28 methods, OmniEEG achieved the best mean rank
in cross-subject evaluation (6.23), whereas UBM-Base
ranked first in few-shot evaluation (7.92).
MIND-EEG-Large ranked second and 12th, respectively.
DenoLEM ranked fifth under both protocols.
Within the MIND-EEG family, mean rank improved
monotonically with model size both overall and in
cross-subject evaluation. In few-shot evaluation,
however, MIND-EEG-Small (15.25) outperformed
MIND-EEG-Base (15.58).

\begin{table}[!t]
\centering
\caption{Mean ranks among 28 methods. Cross and Few denote
cross-subject and few-shot evaluation. The Wins column reports
first-place finishes as a fraction of settings covered.}
\label{tab:overall_rank}
\fontsize{7.8}{9.2}\selectfont
\renewcommand{\arraystretch}{1.08}
\setlength{\tabcolsep}{1.0pt}
\begin{tabular*}{\columnwidth}{@{\extracolsep{\fill}}rlrrrcr@{}}
\toprule
& & \multicolumn{3}{c}{Mean rank ($\downarrow$)} & & \\
\cmidrule(lr){3-5}
Rank & Method & Cross & Few & All & Wins & Size \\
\midrule
1 & \textbf{OmniEEG (FM)} & \textbf{6.23} & 8.50 & \textbf{7.32} & 4/25 & 282M \\
2 & UBM-Base (FM) & 7.23 & \textbf{7.92} & 7.56 & 3/25 & 85M \\
3 & DenoLEM (FM) & 9.23 & 9.42 & 9.32 & 2/25 & 101.3M \\
4 & MIND-EEG-Large (FM) & 7.00 & 13.50 & 10.12 & 1/25 & 108M \\
5 & CBraMod (FM) & 11.00 & 10.17 & 10.60 & 1/25 & 4.0M \\
6 & EEGNet & 12.54 & 10.08 & 11.36 & 4/25 & 2K \\
7 & Conformer & 14.77 & 8.75 & 11.88 & 2/25 & 0.16M \\
7 & LMDA & 12.00 & 11.75 & 11.88 & 1/25 & 3K \\
9 & Deformer & 11.08 & 12.83 & 11.92 & 2/25 & 0.8M \\
9 & MIND-EEG-Base (FM) & 8.54 & 15.58 & 11.92 & 0/25 & 69M \\
11 & Neuro-GPT (FM) & 12.77 & 11.58 & 12.20 & 1/25 & 0.16M \\
12 & ShallowConv & 10.23 & 14.58 & 12.32 & 1/25 & 36K \\
13 & REVE-Base (FM) & 10.00 & 14.92 & 12.36 & 0/25 & 69M \\
14 & MIND-EEG-Small (FM) & 10.77 & 15.25 & 12.92 & 0/25 & 39M \\
15 & MIND-EEG-Tiny (FM) & 12.23 & 16.58 & 14.32 & 0/25 & 18M \\
16 & LaBraM (FM) & 13.77 & 15.17 & 14.44 & 0/25 & 5.8M \\
17 & EEGMamba (FM) & 14.15 & 14.92 & 14.52 & 0/25 & 3.3M \\
17 & TSception & 19.15 & 9.50 & 14.52 & 1/25 & 9K \\
19 & Traditional ML & 21.17 & 9.18 & 15.43 & 2/23 & --- \\
20 & BENDR (FM) & 13.54 & 17.92 & 15.64 & 0/25 & 4.0M \\
21 & BrainOmni-Tiny (FM) & 19.73 & 16.20 & 18.05 & 0/21 & 8.4M \\
22 & CNN-T & 20.85 & 15.08 & 18.08 & 0/25 & 2.8M \\
23 & BIOT-6D (FM) & 19.31 & 16.83 & 18.12 & 0/25 & 3.2M \\
24 & EEGPT (FM) & 18.31 & 19.17 & 18.72 & 0/25 & 25M \\
25 & BrainOmni-Base (FM) & 20.27 & 18.00 & 19.19 & 0/21 & 33M \\
26 & LUNA-Base (FM) & 21.46 & 21.83 & 21.64 & 0/25 & 7.0M \\
27 & SingLEM (FM) & 21.77 & 21.92 & 21.84 & 0/25 & 3.3M \\
28 & TFM (FM) & 24.08 & 23.83 & 23.96 & 0/25 & 1.9M \\

\bottomrule
\end{tabular*}
\end{table}

The parameter counts in Table~\ref{tab:overall_rank}
correspond to the shared encoder for UBM-Base~\cite{modelcard}
and the EEG encoder for REVE-Base~\cite{el2025reve}.
For the remaining models, we adopted the parameter counts
reported in the original
studies~\cite{chen2026mind,omnieegsite,yu2026denolem,compass}.

\subsubsection{Performance Across Tasks}

The relative performance of large-scale EEG-FMs and
specialist decoders varied considerably across tasks and
evaluation protocols (Tables~\ref{tab:bench_1}
and~\ref{tab:bench_2}). On all three MI datasets,
UBM-Base, MIND-EEG-Large, and OmniEEG each outperformed
every specialist in cross-subject evaluation. DenoLEM
did so on BNCI2014004 and BNCI2015001. In few-shot
evaluation, however, the strongest specialist surpassed
the best of the four models by 1.65 to 9.69 percentage
points in BCA. Sleep staging exhibited the opposite
pattern. Deformer achieved the highest cross-subject BCA
on Sleep-EDFx (78.73\%), whereas OmniEEG, UBM-Base,
and MIND-EEG-Large occupied the top three positions
in few-shot evaluation.

SEED was the only dataset on which UBM-Base,
MIND-EEG-Large, and OmniEEG each outperformed every
specialist under both protocols. OmniEEG ranked first
in both settings, whereas DenoLEM surpassed the strongest
specialist on SEED only in cross-subject evaluation.

On EEGMat, OmniEEG achieved the highest cross-subject
BCA (77.72\%), whereas DenoLEM achieved the highest
few-shot BCA (99.15\%). For vigilance estimation on
SEED-VIG, UBM-Base achieved the lowest cross-subject
RMSE (0.1961), followed by OmniEEG (0.2001).
In few-shot evaluation, DenoLEM achieved the lowest
RMSE (0.1175), followed by UBM-Base (0.1181).

Specialist methods achieved the highest BCA under
both protocols for P300 detection, seizure detection,
and SSVEP recognition.
On the two P300 datasets, their advantage over the best
of the four large-scale EEG-FMs was particularly pronounced
in few-shot evaluation, reaching 10.27 and 15.11 percentage
points on BNCI2014009 and BNCI2014008, respectively.
For image matching on Things-EEG2, Neuro-GPT achieved
the highest cross-subject accuracy (80.28\%), whereas
EEGNet achieved the highest few-shot accuracy (89.25\%).

The benefits of increasing model size were also
task-dependent. On TUAB, the four MIND-EEG variants
occupied four of the top five positions, with BCA increasing
monotonically from 82.67\% for Tiny to 83.34\% for Large.
DenoLEM ranked third (82.73\%).
Conversely, MIND-EEG-Tiny substantially outperformed
MIND-EEG-Large in few-shot vigilance estimation on
SEED-VIG (RMSE of 0.1587 versus 0.2566). These results
suggest that increasing model capacity does not
consistently improve downstream EEG decoding performance.

\subsubsection{Pretraining and Downstream Adaptation}

Full fine-tuning outperformed linear probing in 21 of
the 25 settings for OmniEEG, 19 for UBM-Base, 18 for
MIND-EEG-Large, and 17 for DenoLEM. This advantage
was consistent across all four models in 13 settings,
including five of the six MI settings.

To assess the contribution of pretraining, we compared
linear probes trained on frozen UBM-Base encoders with
pretrained or randomly initialized weights across the
six classification datasets with the fewest trials.
Pretraining improved BCA in all 12 settings, with a
median gain of 10.36 percentage points
(Fig.~\ref{fig:ubm_probe_gains}(a)). With pretrained
weights, full fine-tuning outperformed linear probing
in 10 settings, with a median gain of 8.20 percentage
points across all 12 (Fig.~\ref{fig:ubm_probe_gains}(b)).

The relative benefits of pretraining and fine-tuning
varied across tasks. In few-shot evaluation on EEGMat,
pretraining increased BCA from 56.17\% to 88.35\%,
whereas full fine-tuning slightly reduced it to 87.35\%.
In cross-subject evaluation on Nakanishi2015,
pretraining increased BCA from 19.69\% to 37.80\%,
and full fine-tuning further increased it to 91.15\%.

\subsubsection{Potential Pretraining Overlap}

We assessed potential overlap between pretraining and
downstream datasets using EEG-FM-Compass~\cite{compass}
and the available pretraining records of the eight
additional EEG-FMs~\cite{ubm,modelcard,el2025reve,chen2026mind,omnieegsite,yu2026denolem}.
Tables~\ref{tab:bench_1} and~\ref{tab:bench_2} indicate
potential overlap with $\ddagger$. For UBM-Base, five
of the six datasets in Fig.~\ref{fig:ubm_probe_gains}
were flagged. For OmniEEG and DenoLEM, the available
records neither documented nor ruled out overlap.

After excluding the 35 flagged combinations of models
and datasets, we recomputed the rankings within each
setting. UBM-Base and MIND-EEG-Large retained 13 and
20 settings, respectively, whereas OmniEEG and DenoLEM
retained all 25.

OmniEEG ranked first both among EEG-FMs and among all
methods (3.96 and 6.56, respectively), followed by
UBM-Base (4.31 and 6.69) and DenoLEM (5.56 and 8.40).
MIND-EEG-Large ranked sixth among EEG-FMs (6.90)
and seventh among all methods (10.30).

Restricting the comparison to the eight settings
shared by all four models preserved their relative
ordering. Their mean ranks among all eligible methods
were 4.75 for OmniEEG, 6.00 for UBM-Base, 6.75 for
DenoLEM, and 10.12 for MIND-EEG-Large.

\section{Conclusion}
\label{sec:conclusion}

Across the 25 evaluation settings of EEG-FM-Compass,
OmniEEG and DenoLEM achieved the best mean ranks among
the 20 EEG-FMs under full fine-tuning and linear probing,
respectively. When the better score of the two strategies
was used in each setting, UBM-Base ranked first among
the 20 EEG-FMs, whereas OmniEEG ranked first among all
28 methods. DenoLEM and MIND-EEG-Large ranked third
and fourth, respectively, in both comparisons.
In both combined rankings, OmniEEG led cross-subject
evaluation, whereas UBM-Base led within-subject
few-shot evaluation. Nevertheless, specialist decoders
achieved the highest performance in eight of the 12
few-shot settings, highlighting the need for more
effective subject-specific adaptation.

Full fine-tuning outperformed linear probing for all
four models in 13 of the 25 settings. Within the
MIND-EEG family, increasing model size consistently
improved the overall mean rank, yet only nine settings
exhibited monotonic performance gains. These findings
motivate further investigation into the scaling laws
of EEG-FMs, particularly how model capacity, pretraining
data volume, and pretraining objectives jointly influence
the transferability of learned representations across
heterogeneous acquisition systems and EEG paradigms.
Finally, constructing large-scale, high-quality, and
diverse EEG datasets will be essential for advancing
the scalability and generalizability of future EEG-FMs~\cite{liu2025clean}.

\bibliographystyle{IEEEtran}
\bibliography{references}

@article{compass,
  author = {Dingkun Liu and Yuheng Chen and Zhu Chen and Zhenyao Cui and Yaozhi Wen and Jiayu An and Jingwei Luo and Dongrui Wu},
  title = {{EEG-FM-Compass}: Progress, benchmarking and future directions for {EEG} foundation models},
  journal = {National Science Review},
  year = {2026},
  volume = {13},
  number = {22},
  pages = {nwag466},
  doi = {10.1093/nsr/nwag466}
}

@misc{ubm,
  author = {Hubert Banville and St{\'e}phane d'Ascoli and Simon Dahan and Julien Gadonneix and Bruno Aristimunha and Yohann Benchetrit and Pierre Guetschel and J{\'e}r{\'e}my Rapin and Marl{\`e}ne Careil and Jarod L{\'e}vy and Saarang Panchavati and Antoine Ratouchniak and Linnea Evanson and Mingfang (Lucy) Zhang and Elisa Cascardi and Katelyn Begany and Teon Brooks and Josephine Raugel and Sophia Houhamdi and Corentin Bel and Andrea {Santos Revilla} and C{\'e}dric Rommel and Bhargav Kowshik and Juan {Cobos {\'A}lvarez} and Cuong {Trinh Manh} and Quoc Duc Nguyen and Julie Bonnaire and Pierre Bourdillon and Christophe Pallier and Thomas Moreau and Arnaud Delorme and Jean-R{\'e}mi King},
  title = {{Universal Brain Model}: A unified architecture to scale with human brain activity},
  year = {2026},
  howpublished = {Technical report},
  url = {https://github.com/facebookresearch/universal-brain/blob/main/paper/universal_brain_model.pdf}
}

@misc{modelcard,
  author = {{AI at Meta}},
  title = {{Universal Brain Model (Base)}},
  howpublished = {Model card and public checkpoint, Hugging Face},
  year = {2026},
  url = {https://huggingface.co/facebook/universal-brain-base}
}

@article{eegnet,
  author = {Vernon J. Lawhern and Amelia J. Solon and Nicholas R. Waytowich and Stephen M. Gordon and Chou P. Hung and Brent J. Lance},
  title = {{EEGNet}: A compact convolutional neural network for {EEG}-based brain--computer interfaces},
  journal = {Journal of Neural Engineering},
  volume = {15},
  number = {5},
  pages = {056013},
  year = {2018},
  doi = {10.1088/1741-2552/aace8c}
}

@article{bendr,
  author = {Demetres Kostas and St{\'e}phane Aroca-Ouellette and Frank Rudzicz},
  title = {{BENDR}: Using transformers and a contrastive self-supervised learning task to learn from massive amounts of {EEG} data},
  journal = {Frontiers in Human Neuroscience},
  volume = {15},
  pages = {653659},
  year = {2021},
  doi = {10.3389/fnhum.2021.653659}
}

@inproceedings{labram,
  author = {Wei-Bang Jiang and Li-Ming Zhao and Bao-Liang Lu},
  title = {Large brain model for learning generic representations with tremendous {EEG} data in {BCI}},
  booktitle = {Proceedings of the International Conference on Learning Representations},
  year = {2024}
}

@article{liu2026mirepnet,
  title={{MIR}ep{N}et: A pipeline and pre-trained model for {EEG}-based motor imagery classification},
  author={Liu, Dingkun and Chen, Zhu and Luo, Jingwei and Lian, Shijie and Chen, Yuheng and Hou, Shaojie and Zhu, Xiaolian and Wu, Dongrui},
  journal={Knowledge-Based Systems},
  pages={115966},
  year={2026},
  publisher={Elsevier}
}

@article{el2025reve,
  title={{REVE}: A foundation model for {EEG}-adapting to any setup with large-scale pretraining on 25,000 subjects},
  author={El Ouahidi, Yassine and Lys, Jonathan and Th{\"o}lke, Philipp and Farrugia, Nicolas and Pasdeloup, Bastien and Gripon, Vincent and Jerbi, Karim and Lioi, Giulia},
  journal={Advances in Neural Information Processing Systems},
  volume={38},
  pages={22541--22577},
  year={2026}
}

@article{chen2026mind,
  title={{MIND-EEG}: Scaling {EEG} Foundation Models with 800k Hours of Heterogeneous Data},
  author={Chen, Zhige and Liu, Zehao and Qin, Chengxuan and Yang, Rui and Tan, Kay Chen and Wu, Jibin},
  journal={arXiv preprint arXiv:2612.24072},
  year={2026}
}

@misc{omnieegsite,
  author       = {{Omni-Intel}},
  title        = {{OmniEEG} 0.1},
  howpublished = {Project page},
  year         = {2026},
  url          = {https://omni-intel.cn/omnieeg-0.1}
}

@article{lu2026omnieegbench,
  author  = {Ziling Lu and Zongsheng Li and Xinke Shen and Kexin Lou
             and Yingyue Xin and Xiaoqi Chen and Shinan Wang and Xiang Chen
             and Jiahao Fan and Chenyu Huang and Xin Xu and Zhoujie Hou
             and Chen Wei and Quanying Liu},
  title   = {{OmniEEG-Bench}: A standardized evaluation benchmark for
             {EEG} foundation models},
  journal = {arXiv preprint arXiv:2606.00815},
  year    = {2026},
  url     = {https://arxiv.org/abs/2606.00815}
}

@article{chen2026arena,
  author  = {Zhige Chen and Shu Peng and Chengxuan Qin and Rui Liu
             and Rui Yang and Kay Chen Tan and Jibin Wu},
  title   = {Benchmarking {EEG} foundation models at scale:
             Lessons from 20,000 evaluations},
  journal = {arXiv preprint arXiv:2609.32743},
  year    = {2026},
  url     = {https://arxiv.org/abs/2609.32743}
}

@article{riccio2013_14009,
  title={Attention and P300-based {BCI} performance in people with amyotrophic lateral sclerosis},
  author={Riccio, Angela and Simione, Luca and Schettini, Francesca and Pizzimenti, Alessia and Inghilleri, Maurizio and Belardinelli, Marta Olivetti and Mattia, Donatella and Cincotti, Febo},
  journal={Frontiers in Human Neuroscience},
  volume={7},
  pages={732},
  year={2013},
  publisher={Frontiers Media SA}
}

@article{Shoeb2009chbmit,
  author  = {Shoeb, Ali Hossam},
  school  = {Massachusetts Institute of Technology},
  title   = {Application of machine learning to epileptic seizure onset detection and treatment},
  year    = {2009},
  address = {Cambridge, MA}
}

@inproceedings{cbramod,
  author = {Jiquan Wang and Sha Zhao and Zhiling Luo and Yangxuan Zhou and Haiteng Jiang and Shijian Li and Tao Li and Gang Pan},
  title = {{CBraMod}: A criss-cross brain foundation model for {EEG} decoding},
  booktitle = {Proceedings of the International Conference on Learning Representations},
  year = {2025}
}

@inproceedings{xiong,
  author = {Wei Xiong and Jiangtong Li and Jie Li and Kun Zhu and Changjun Jiang},
  title = {{EEG-FM-Bench}: A comprehensive benchmark for the systematic evaluation and diagnostic analyses of {EEG} foundation models},
  booktitle = {Proceedings of the 43rd International Conference on Machine Learning},
  series = {Proceedings of Machine Learning Research},
  volume = {306},
  pages = {140324--140359},
  year = {2026},
  publisher = {PMLR}
}

@article{tangermann2012BCICIV2A,
  title={Review of the {BCI} competition {IV}},
  author={Tangermann, Michael and M{\"u}ller, Klaus-Robert and Aertsen, Ad and Birbaumer, Niels and Braun, Christoph and Brunner, Clemens and Leeb, Robert and Mehring, Carsten and Miller, Kai J and M{\"u}ller-Putz, Gernot R and others},
  journal={Frontiers in Neuroscience},
  volume={6},
  pages={55},
  year={2012}
}

@article{leeb2007BCICIV2B,
  title={Brain--computer communication: motivation, aim, and impact of exploring a virtual apartment},
  author={Leeb, Robert and Lee, Felix and Keinrath, Claudia and Scherer, Reinhold and Bischof, Horst and Pfurtscheller, Gert},
  journal={IEEE Trans. on Neural Systems and Rehabilitation Engineering},
  volume={15},
  number={4},
  pages={473--482},
  year={2007},
  publisher={IEEE}
}

@article{faller2012_15001,
  title={Autocalibration and recurrent adaptation: Towards a plug and play online {ERD}-{BCI}},
  author={Faller, Josef and Vidaurre, Carmen and Solis-Escalante, Teodoro and Neuper, Christa and Scherer, Reinhold},
  journal={IEEE Trans. on Neural Systems and Rehabilitation Engineering},
  volume={20},
  number={3},
  pages={313--319},
  year={2012},
  publisher={IEEE}
}

@article{arico2014,
  author = {P. Aric{\`o} and F. Aloise and F. Schettini and S. Salinari and D. Mattia and F. Cincotti},
  title = {Influence of {P300} latency jitter on event related potential-based brain-computer interface performance},
  journal = {Journal of Neural Engineering},
  volume = {11}, number = {3}, pages = {035008}, year = {2014}, doi = {10.1088/1741-2560/11/3/035008}
}

@inproceedings{lopez2015tuab,
  title={Automated identification of abnormal adult {EEG}s},
  author={Lopez, Sebas and Suarez, G and Jungreis, D and Obeid, I and Picone, Joseph},
  booktitle={2015 IEEE Signal Processing in Medicine and Biology Symposium},
  pages={1--5},
  year={2015},
  organization={IEEE}
}

@article{kemp2000sleepedfx,
  title={Analysis of a sleep-dependent neuronal feedback loop: the slow-wave microcontinuity of the {EEG}},
  author={Kemp, Bob and Zwinderman, Aeilko H and Tuk, Bert and Kamphuisen, Hilbert AC and Oberye, Josefien JL},
  journal={IEEE Trans. on Biomedical Engineering},
  volume={47},
  number={9},
  pages={1185--1194},
  year={2000},
  publisher={IEEE}
}

@article{zheng2015seed,
  title={Investigating critical frequency bands and channels for {EEG}-based emotion recognition with deep neural networks},
  author={Zheng, Wei-Long and Lu, Bao-Liang},
  journal={IEEE Trans. on Autonomous Mental Development},
  volume={7},
  number={3},
  pages={162--175},
  year={2015},
  publisher={IEEE}
}

@article{nakanishi2015nakanishi,
  title={A comparison study of canonical correlation analysis based methods for detecting steady-state visual evoked potentials},
  author={Nakanishi, Masaki and Wang, Yijun and Wang, Yu-Te and Jung, Tzyy-Ping},
  journal={PloS one},
  volume={10},
  number={10},
  pages={e0140703},
  year={2015},
  publisher={Public Library of Science San Francisco, CA USA}
}

@article{zyma2019eegmat,
  title={Electroencephalograms during mental arithmetic task performance},
  author={Zyma, Igor and Tukaev, Sergii and Seleznov, Ivan and Kiyono, Ken and Popov, Anton and Chernykh, Mariia and Shpenkov, Oleksii},
  journal={Data},
  volume={4},
  number={1},
  pages={14},
  year={2019},
  publisher={MDPI}
}

@article{gifford2022things2,
  title={A large and rich {EEG} dataset for modeling human visual object recognition},
  author={Gifford, Alessandro T and Dwivedi, Kshitij and Roig, Gemma and Cichy, Radoslaw M},
  journal={NeuroImage},
  volume={264},
  pages={119754},
  year={2022},
  publisher={Elsevier}
}

@article{zheng2017multimodal,
  title={A multimodal approach to estimating vigilance using {EEG} and forehead EOG},
  author={Zheng, Wei-Long and Lu, Bao-Liang},
  journal={Journal of Neural Engineering},
  volume={14},
  number={2},
  pages={026017},
  year={2017},
  publisher={iOP Publishing}
}

@inproceedings{xiao2025brainomni,
  author    = {Qinfan Xiao and Ziyun Cui and Chi Zhang and Siqi Chen
               and Wen Wu and Andrew Thwaites and Alexandra Woolgar
               and Bowen Zhou and Chao Zhang},
  title     = {{BrainOmni}: A Brain Foundation Model for Unified
               {EEG} and {MEG} Signals},
  booktitle = {Advances in Neural Information Processing Systems},
  volume    = {38},
  year      = {2025},
  doi       = {10.52202/085713-1375}
}

@article{liu2025sdda,
  title={{SDDA}: Spatial distillation based distribution alignment for cross-headset {EEG} classification},
  author={Liu, Dingkun and Li, Siyang and Wang, Ziwei and Li, Wei and Wu, Dongrui},
  journal={IEEE Trans. on Biomedical Engineering},
  year={2025},
  publisher={IEEE}
}

@article{liu2025clean,
  title={{CLEAN-MI}: A scalable and efficient pipeline for constructing high-quality neurodata in motor imagery paradigm},
  author={Liu, Dingkun and Chen, Zhu and Wu, Dongrui},
  journal={arXiv preprint arXiv:2506.11830},
  year={2025}
}

@misc{yu2026denolem,
  title  = {{DenoLEM}: A {DENOising} Large {EEG} Model for Heterogeneous Montages},
  author = {Yu, Yang and Ding, Liang and Zhang, Yifan and Liu, Yingxin and Li, Jie and Zeng, Ling-Li and Hu, Dewen},
  year   = {2026},
  url    = {https://denolem.savorcode.com}
}
\end{document}